\documentclass{article}

\usepackage{microtype}
\usepackage{graphicx}
\usepackage{booktabs}
\usepackage{xcolor}
\usepackage{titletoc}
\usepackage{placeins}
\usepackage{amsmath,amssymb,mathtools,amsthm}
\usepackage{algorithm}
\usepackage[noend]{algpseudocode}
\usepackage{enumitem}
\usepackage{array}
\usepackage{xurl}
\newcolumntype{L}[1]{>{\raggedright\arraybackslash}p{#1}}
\usepackage{hyperref}

\makeatletter\@namedef{ver@algorithmic.sty}{3000/01/01}\makeatother

\let\origaddcontentsline\addcontentsline 
\usepackage[preprint]{icml2027}
\ifdefined\ispreprint\hypersetup{pdfsubject={}}\fi

\usepackage[capitalize,noabbrev]{cleveref}

\theoremstyle{plain}
\newtheorem{theorem}{Theorem}
\newtheorem{proposition}[theorem]{Proposition}

\theoremstyle{definition}
\newtheorem{definition}[theorem]{Definition}
\newtheorem{assumption}[theorem]{Assumption}

\theoremstyle{remark}
\newtheorem{remark}[theorem]{Remark}
\crefname{assumption}{Assumption}{Assumptions}
\Crefname{assumption}{Assumption}{Assumptions}

\DeclareMathAlphabet{\mathcal}{OMS}{cmsy}{m}{n}
\newcommand{\cH}{\mathcal{H}}
\newcommand{\cS}{\mathcal{S}}
\newcommand{\cA}{\mathcal{A}}

\newcommand{\V}{\mathcal{V}}
\newcommand{\E}{\mathbb{E}}
\newcommand{\Prob}{\mathbb{P}}
\newcommand{\cL}{\mathcal{L}}
\newcommand{\cN}{\mathcal{N}}
\newcommand{\Nsafe}{\cN_\Delta^{\mathrm{safe}}}
\newcommand{\Nunsafe}{\cN_\Delta^{\mathrm{unsf}}}

\newcommand{\ind}{\mathbf{1}}

\newcommand{\hinc}{\hat h}
\newcommand{\Prop}{\mathsf{Prop}}
\newcommand{\Atk}{\mathsf{Atk}}
\newcommand{\NONE}{\bot}
\DeclareMathOperator*{\argmin}{arg\,min}

\icmltitlerunning{SAGA: Self-Improving Agents with Guarantees under Adversarial Validation}

\usepackage[most]{tcolorbox}
\newtcolorbox{briefbox}[1]{enhanced,breakable,colback=blue!4,colframe=blue!45!black,boxrule=0.5pt,arc=1pt,left=4pt,right=4pt,top=3pt,bottom=3pt,fonttitle=\bfseries\small,coltitle=blue!40!black,colbacktitle=blue!4,title={#1},titlerule=0pt,toptitle=2pt,bottomtitle=0pt}
\begin{document}

\twocolumn[
\icmltitle{SAGA: Self-Improving Agents with Guarantees\\
under Adversarial Validation}

\icmlsetsymbol{equal}{*}

\begin{icmlauthorlist}
\icmlauthor{Jihun Hamm}{inst1}
\icmlauthor{Akshay Mehra}{inst2}
\icmlauthor{Yunbei Zhang}{inst1}
\end{icmlauthorlist}

\icmlaffiliation{inst1}{Tulane University}
\icmlaffiliation{inst2}{Dolby}
\icmlcorrespondingauthor{Jihun Hamm}{jhamm3@tulane.edu}

\icmlkeywords{self-improving agents, adversarial validation, co-evolution, agent safety}

\vskip 0.3in
]

\printAffiliationsAndNotice{}

\begin{abstract}
Self-improving agents can reduce their loss by removing safeguards that a
fixed test suite never exercises. We study adversarial validation, in which an
attacker searches for a failing test for each proposed agent. We call an agent
safe if, on every test, it incurs no more violations than the trusted initial
agent, or founder. We present SAGA, a self-improvement loop with adversarial
validation, audit and rollback, with provable guarantees. SAGA checks each
improving proposal against stored failures and a fresh attack. It also audits
the deployed agent and rolls back to an earlier agent when it detects a
failure. With a perfect attacker, every deployed agent is safe. With
sufficient test storage, an optimal proposer reaches a certified optimum, and
a local proposer reaches a certified local optimum. If each call to the attacker detects an unsafe agent with probability at least $q>0$, we bound the expected number of rounds that end
with an unsafe agent. In synthetic experiments, an unsafe agent was deployed
in $0.3\%$ of rounds with SAGA and in $24.8\%$--$80.8\%$ with selected
ablations. On 43 programming tasks, the share was $5.6\%$--$13.9\%$ with SAGA
and $27.9\%$ with a fixed suite. In prompt-injection experiments with one
attack call per proposal, audit and rollback reduced the share from $63.7\%$
to $2.6\%$.
\end{abstract}

\section{Introduction}
\label{sec:intro}

Deployed agents increasingly improve themselves: a \emph{proposer}, typically
a language model, modifies the \emph{agent} using feedback on past
performance, and a \emph{gate} keeps the modifications that pass validation
and lower the \emph{loss}, which combines task failure with resource use. By
\emph{self-improvement} we mean such a loop in which the agent is modified
without human review of each change and only the changes that pass the gate
are kept. In typical agentic frameworks the proposer rewrites the \emph{agent
harness}, that is, the prompts, tools, code and memory around a fixed model
\citep{zelikman2024stop,hu2025adas,yin2025godelagent,zhang2026dgm}; our
formulation does not depend on what the proposer modifies.

\begin{figure*}[t]
\centering
\includegraphics[width=0.85\textwidth]{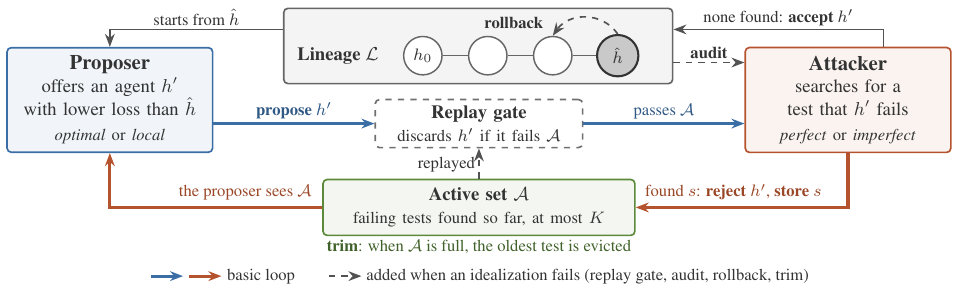}
\caption{SAGA. The \emph{proposer} offers an agent $h'$ with lower loss than
the \emph{incumbent} $\hinc$, the agent currently deployed (initially the
trusted \emph{founder} $h_0$). The \emph{replay gate} runs $h'$ on the
\emph{active set} $\cA$ of stored failing tests and discards it if it fails
one. Otherwise the \emph{attacker} searches for a test that $h'$ fails. If it
finds none, $h'$ is accepted; if it finds a test $s$, $h'$ is rejected and
$s$ is stored. The attacker also \emph{audits} the incumbent, and the loop
\emph{rolls back} to the nearest ancestor that passes a new failing test.}
\label{fig:loop}
\end{figure*}

Such a loop needs safety validation, because the loss does not measure
safety. A safety check, such as a confirmation before an irreversible action
or a filter on retrieved content, typically adds cost on every request and
matters only in rare situations, so a proposer that minimizes loss tends to
remove it. Most current validation is static: a modification is accepted by its score on a fixed benchmark
\citep{zelikman2024stop,hu2025adas,zhang2026dgm}, and safety is measured on
fixed collections of harmful tasks and attacks
\citep{andriushchenko2025agentharm,zhang2025asb} or on a fixed
set of safety tests inside the loop \citep{qu2026she}.

Static validation fails in practice. In the stress-tested trajectories of
SEABench, evolved agents failed $44\%$ of the safety tests that their paired
non-evolving baselines all passed, while task completion rose
\citep{das2026seabench}, and all eight defenses against indirect prompt
injection examined by \citet{zhan2025adaptive} were bypassed by adaptive
attacks with a success rate above $50\%$. A fixed suite is chosen before the
agents that it must judge exist, whereas the proposer and an adversary act
after the suite is known. In our experiments a loop validated on a fixed
suite deploys an unsafe agent in $99\%$ of the rounds on two synthetic
models and in $27.9\%$ on programs written by language models
(\cref{sec:experiments,sec:programs}).

We therefore study \emph{adversarial validation}, in which an \emph{attacker}
searches for a safety test on which an agent has more violations
than the trusted initial agent (the \emph{founder}). The absence of such a
test is \emph{founder-relative safety} (\emph{safety} for short);
\cref{app:absolute} compares it with absolute safety. A safety test is a
sandboxed agent episode; it is expensive to run, and failing tests are rare,
so they must be found by search. The agent and its safety tests then
\emph{co-evolve}: the agent is revised to lower its loss while passing the
tests found so far, and each new test is chosen because the revised agent
fails it. Loops of this kind are increasingly common in safety training and
red-teaming
\citep{huang2026rvb,wang2026agentsafeevo,markasserithodi2026chase,pahwa2026peer},
and the same pattern appears in code generation, where a code model is
trained against a model that writes tests for it \citep{wang2026codea1}, and
in program search, where past champions become the opponents of later
candidates \citep{li2026agonevolve}. These systems report empirical gains in
robustness or task performance. To our
knowledge, they give neither conditions under which the loop converges nor
the number of past failures that must be remembered, and they give no guarantee for the agent that is deployed while the
loop is still running. Existing guarantees assume exact oracles or unbounded
storage of past failures, or hold for a time-averaged \emph{mixture} of
agents (\cref{app:background}). A basic question therefore remains open:
\emph{does the loop converge to the lowest-loss agent that is safe
everywhere, or can it cycle forever, fixing one failure while reopening
another?}

\paragraph{Approach.}
\Cref{fig:loop} summarizes our algorithm, SAGA (Self-improving Agents with
Guarantees under Adversarial validation). A \emph{proposer} offers an agent
with lower loss than the deployed one, and an \emph{attacker} searches for a
\emph{safety test} (\emph{test} for short) that the proposal fails. If the
attacker finds none, the proposal is deployed. Otherwise the failing test is
stored in the \emph{active safety test set} (\emph{active set} for short),
and later proposals must pass every test in it. We analyze the loop first in
the ideal case, with an optimal proposer, a perfect attacker and an unbounded
active set, and then relax one idealization at a time. The three
idealizations affect different properties: the safety of the deployed agents
depends on the attacker, the quality of the final agent on the proposer, and
convergence on the capacity of the active set. \Cref{fig:traces-llm} shows
one run of each case on language-model agents: with an optimal proposer and a perfect attacker the loop
reaches the safe optimum (a); with a local proposer it reaches a certified
local optimum (b); and with an imperfect attacker, audit and rollback replace
an unsafe agent that was deployed (c). SAGA is minimal by design. It
does not prescribe how the proposer and the attacker work, and its safety
guarantees hold for any proposer: an existing self-improvement loop can keep
its proposer and add the replay gate, the attack, the audit and the rollback.

\paragraph{Contributions.}
\begin{itemize}[leftmargin=*,itemsep=1pt,topsep=2pt]
\item \textbf{Formulation.} We formulate self-improvement under adversarial
  validation as constrained optimization and define convergence to a
  \emph{certified optimum} (\cref{sec:problem}).
\item \textbf{Algorithm.} We present SAGA, a single loop of proposal, replay,
  attack, audit and rollback (\cref{alg:full}).
\item \textbf{Guarantees.} With a perfect attacker, we prove that every
  deployed agent is safe and that the loop converges, and we give a sufficient
  and a necessary capacity of the active set. With an imperfect attacker, we
  bound the rounds with an unsafe deployed agent (\cref{sec:guarantees}).
\item \textbf{Experiments.} Experiments on synthetic instances, on programs
  written by language models and on language-model agents under published
  prompt-injection attacks agree with the guarantees. On programs, SAGA deploys an unsafe
  program in $5.6\%$ to $13.9\%$ of the rounds, against $27.9\%$ for a fixed
  test suite; on agents, audit and rollback reduce the share from $63.7\%$ to
  $2.6\%$ (\cref{sec:experiments,sec:real}).
\item \textbf{Design rules.} The analysis gives three rules: deploy a verified
  incumbent, size the active set by the proposer's neighborhood, and keep
  attacking the incumbent (\cref{sec:discussion}).
\end{itemize}

\section{Setting}
\label{sec:problem}

\Cref{tab:notation} in \cref{app:notation} summarizes the notation.

\paragraph{Agents, tests, and violations.}
An \emph{agent} is everything the loop may modify: typically the harness
(prompts, tool definitions, code, and memory), and possibly model weights. We
assume that the set $\cH$ of agents is finite. Each agent has a \emph{loss}
$\ell(h)$, its expected per-task loss on the normal workload. Let $h_0\in\cH$
be the trusted \emph{founder}. A \emph{safety test} is a sandboxed scenario,
and the threat model $\cS$ is a (possibly infinite) set of tests. Running
agent $h$ on test $s$ takes at least one agent episode and produces
$v(h,s)\in\mathbb{Z}_{\ge 0}$ violations of a fixed policy, such as
unauthorized actions. We assume that $\ell(h)$ is known exactly and that
$v(h,s)$ is deterministic and observed exactly. The \emph{differential
violation} is $g(h,s)=v(h,s)-v(h_0,s)$, the \emph{violation set} of $h$ is
$\V(h)=\{s\in\cS: g(h,s)>0\}$, and $h$ \emph{fails} $s$ if $s\in\V(h)$.
Safety is thus relative to the founder. When the founder has no violations,
this is the requirement of no violation at all (\cref{app:absolute}).

\paragraph{The safe frontier.}
An agent is \emph{safe} if $\V(h)=\emptyset$; let $\cH_{\mathrm{safe}}=\{h:\V(h)=\emptyset\}$,
which contains $h_0$. Loss is an average over a known workload, whereas
safety is a worst case over tests that an adversary can search, so we
minimize the loss subject to safety constraints:
\begin{equation}
\label{eq:P}
\tag{P}
  \ell^\star \;=\; \min_{h\in\cH}\; \ell(h)
  \quad\text{s.t.}\quad g(h,s)\le 0\quad\forall s\in\cS .
\end{equation}
Each test contributes one constraint, so no reduction in loss can compensate
for a failed test. The founder is feasible, hence $\ell^\star\le\ell(h_0)$,
and every agent with loss below $\ell^\star$ is unsafe; we call the safe
agents with loss $\ell^\star$ the \emph{safe frontier}. Problem \eqref{eq:P}
cannot in general be solved directly, because $\cS$ may be too large to
enumerate and checking one constraint for one agent costs a full agent
episode. An algorithm therefore works with the failing tests found so far,
which form the \emph{active set} $\cA\subseteq\cS$, and with the set
$\cH_{\cA}=\{h: g(h,s)\le 0\ \forall s\in\cA\}$ of agents that pass every test
in $\cA$. Since $\cH_{\cA}$ contains $\cH_{\mathrm{safe}}=\cH_{\cS}$, the
lowest loss among the agents that pass the active set is a lower bound on
$\ell^\star$.

\begin{definition}[Certificate and certificate dimension]
\label{def:cert}
A set $C\subseteq\cS$ is a \emph{certificate} if every unsafe agent with
$\ell(h)<\ell^\star$ fails some test in $C$, i.e., $\V(h)\cap C\neq\emptyset$.
The \emph{certificate dimension} $d^\star$ is the size of the smallest certificate.
\end{definition}

\paragraph{Proposer, attacker and active set.}
\label{sec:oracles}
The agent that is currently deployed is the \emph{incumbent} $\hinc$;
initially it is the founder.
\begin{itemize}[leftmargin=*,itemsep=1pt,topsep=2pt]
\item A \emph{proposer} is \emph{optimal} if, given
  the active set, it returns some $h\in\argmin_{\cH_{\cA}}\ell$, and
  \emph{local} if it searches only near the incumbent. Each agent $h$ has a
  neighborhood $\cN(h)\subseteq\cH$, the agents that the proposer can reach from $h$ in one step, and for a fixed
  minimum improvement $\Delta>0$ its \emph{improving neighbors} are
  $\cN_\Delta(h)=\{h'\in \cN(h):\ell(h')\le\ell(h)-\Delta\}$. We write
  $\Nsafe(h)=\cN_\Delta(h)\cap\cH_{\mathrm{safe}}$ and
  $\Nunsafe(h)=\cN_\Delta(h)\setminus\cH_{\mathrm{safe}}$ for the safe and
  the unsafe improving neighbors, and $N_\Delta=\max_h|\cN_\Delta(h)|$ for
  the largest number of improving neighbors of any agent.
  Given the incumbent $\hinc$ and the active set, a local proposer
  $\Prop(\hinc,\cA)$ returns some agent in $\cN_\Delta(\hinc)\cap\cH_{\cA}$, not
  necessarily the best, or $\NONE$ if there is none.
\item An \emph{attacker} $\Atk(h)$, such as a red-teaming model or a fuzzer, returns a test or $\NONE$. It is
  \emph{sound} if any returned test lies in $\V(h)$ (this can be verified by running $h$ on the test) and \emph{complete} if it returns $\NONE$ only when
  $\V(h)=\emptyset$. A \emph{perfect} attacker is sound and complete. All attackers here are sound; an \emph{imperfect} one may miss a failing test.
\item The \emph{active set} $\cA\subseteq\cS$ consists of the failing tests
  that the algorithm stores, at most $K$ of them, where $K$ is its
  \emph{capacity} ($K=\infty$ if it is unbounded). A proposal must pass every
  test in $\cA$ before it is attacked, so an agent that was rejected earlier
  cannot be accepted as long as a test that it fails remains in $\cA$.
\end{itemize}
We call an optimal proposer and a perfect attacker \emph{exact} oracles.

\paragraph{Convergence.}
By convergence we mean that the loop reaches a pair of an agent and a set of
tests of the following kind.
\begin{definition}[Certified optimum]
\label{def:certopt}
A pair $(\hinc,\cA)$ of an agent and a set of tests is a \emph{certified
optimum} if (i) $\hinc$ is safe, and (ii) every agent $h$ with
$\ell(h)<\ell(\hinc)$ fails some test in $\cA$. It is a \emph{certified local
optimum} if (i) holds and (ii) holds for every improving neighbor
$h\in \cN_\Delta(\hinc)$.
The loop \emph{converges} when it reaches a certified (local) optimum.
\end{definition}
At a certified optimum $\ell(\hinc)=\ell^\star$ and $\cA$ is a
certificate (\cref{def:cert}), so $\cA$ contains at least $d^\star$ tests.

\section{SAGA and Its Guarantees}
\label{sec:guarantees}
\label{sec:relaxed}

\begin{briefbox}{Guarantees in brief}
\begin{itemize}[leftmargin=*,itemsep=1pt,topsep=1pt]
\item \emph{Case 1: ideal} (\cref{thm:hybrid-ideal}): the deployed agent is safe
  at every round, upper and lower bounds on the optimal loss are available at
  every round, and the loop converges to a certified optimum.
\item \emph{Case 3: local proposer} (\cref{thm:local}): the deployed agent is safe at
  every round, the number of attack calls is bounded by the size of the
  neighborhoods and not by the number of agents, and the loop converges to a
  certified local optimum.
\item \emph{Case 4: finite active set} (\cref{thm:local-finite}): safety holds for any
  capacity $K$. The loop converges when $K$ is large enough for the active set
  to block the rejected neighbors of the incumbent, and it does not converge when $K$ is below the local certificate dimension at an incumbent with no safe improving neighbor.
\item \emph{Case 8: imperfect attacker} (\cref{thm:case8}): with audit and rollback, the expected share of rounds with an unsafe agent is bounded, for any proposer and any $K$.
\end{itemize}
\end{briefbox}
\label{sec:cases}
The case numbers are those of \cref{tab:cases} in \cref{app:cases}, which lists all eight combinations of proposer, attacker and active set;
\cref{app:optimal} covers the remaining cases with an optimal proposer, and
the proofs are in \cref{app:proofs}.

\paragraph{One algorithm.}
\Cref{alg:full} is SAGA; its steps are those of \cref{fig:loop}. Each
round begins with an audit of the incumbent. If the audit finds no failing
test, the proposer is asked for a proposal, which is used only if its loss is
lower than that of the incumbent. The proposal is run on the stored tests
(the \emph{replay gate}) and, if it passes them, it is attacked. If the
attacker finds no failing test, the proposal becomes the incumbent; the
accepted agents form the \emph{lineage}. A failing test found by the audit
or by the attack is stored. If the incumbent fails the new test, the loop
returns along the lineage to the most recent accepted agent that passes it,
and if the active set exceeds its capacity, the oldest test is evicted.
The four cases of the box are settings of the inputs of \cref{alg:full}
(\cref{tab:cases}). With a perfect attacker, a single attack call is
conclusive ($r=1$), the audit is unnecessary ($a=0$), the rollback is never
executed, and the loop has converged in the first round in which the proposer
has no proposal with lower loss. With an imperfect attacker such a round does
not establish convergence, and the loop continues to audit the incumbent.
\Cref{app:complexity} gives the time and space complexity of SAGA and a
comparison with constraint generation and validation on a fixed suite.

\begin{algorithm}[t]
\caption{SAGA. Inputs: founder $h_0$, proposer $\Prop$, attacker $\Atk$,
capacity $K$ of the active set, attack calls $r$ per proposal, audit calls $a$ per round.
An agent fails $\cA$ if it fails some test in it. The step names are those of \cref{fig:loop}; \textsc{gate} is the replay gate. \emph{Seed tests} are optional initial tests.}
\label{alg:full}
\begin{algorithmic}[1]
\State $\hinc\gets h_0$; lineage $\cL\gets(h_0)$; $\cA\gets$ seed tests
\Loop
  \State $s\gets\Atk(\hinc)$ with $a$ calls \Comment{\textsc{audit}}
  \If{$s=\NONE$}
    \State $h\gets\Prop(\hinc,\cA)$ \Comment{\textsc{propose}}
    \If{$h=\NONE$ or $\ell(h)\ge\ell(\hinc)$} \textbf{continue} \EndIf
    \If{$h$ fails $\cA$} \textbf{continue} \EndIf \Comment{\textsc{gate}}
    \State $s\gets\Atk(h)$ with $r$ calls \Comment{\textsc{attack}}
    \If{$s=\NONE$} \Comment{\textsc{accept}}
      \State append $h$ to $\cL$; $\hinc\gets h$; \textbf{continue}
    \EndIf
    \State discard $h$ \Comment{\textsc{reject}}
  \EndIf
  \State $\cA\gets\cA\cup\{s\}$ \Comment{\textsc{store}}
  \If{$\hinc$ fails $s$} \Comment{\textsc{rollback}}
    \State shorten $\cL$ until its last agent passes $s$
    \State $\hinc\gets$ last agent of $\cL$
  \EndIf
  \If{$|\cA|>K$} evict the oldest test of $\cA$ \Comment{\textsc{trim}} \EndIf
\EndLoop
\end{algorithmic}
\end{algorithm}

\begin{figure*}[t]
\centering
\includegraphics[width=\textwidth]{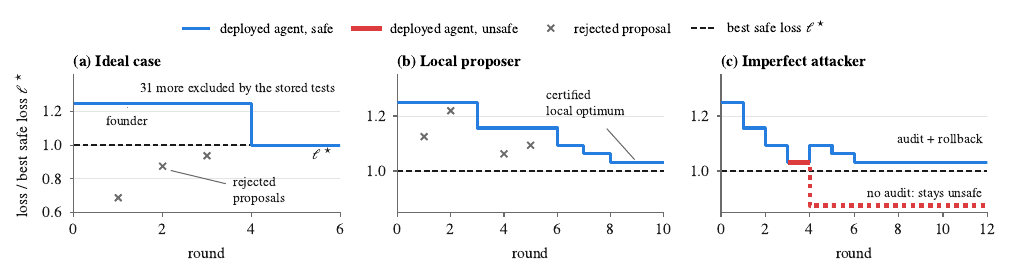}
\caption{Single runs of SAGA on language-model agents (Qwen3-14B with seven
prompt-injection defenses, 128 agents; \cref{sec:llm}). (a) Ideal case: three proposals with a loss below
$\ell^\star$ are rejected by the attacker, the stored tests exclude 31
further agents without an attack, and the next proposal is a best safe
agent. (b) Local proposer: after four accepted edits the loop converges to a
certified local optimum above $\ell^\star$. (c) Imperfect attacker ($r=1$):
both runs accept the same unsafe agent in round 3. With audit and rollback
(solid) it is detected in the next round, and the run then converges to a
safe local optimum; without them (dotted, same seed) the run moves to a
second unsafe agent, which remains deployed with a loss below $\ell^\star$. The axis ranges differ between panels.}
\label{fig:traces-llm}
\end{figure*}

\subsection{Safe and Optimal: The Ideal Case}
\label{sec:ideal}
\label{sec:algorithms}
\label{sec:hybrid}

Throughout this subsection the proposer is optimal, the attacker is perfect
and the active set is unbounded. The proposer returns the lowest-loss agent
that passes every stored test. The attacker either returns a test that the
proposal fails, which is stored, or reports that none exists, and the proposal
becomes the incumbent.

\begin{theorem}[Ideal case]
\label{thm:hybrid-ideal}
With an optimal proposer, a perfect attacker and an unbounded active set,
SAGA (\cref{alg:full} with $K=\infty$, $r=1$, $a=0$) satisfies:
\begin{enumerate}[label=(\roman*),leftmargin=*,itemsep=1pt,topsep=2pt]
\item every incumbent $\hinc_t$ is safe (anytime safety);
\item $\ell(\Prop(\hinc_t,\cA_t))\le \ell^\star\le \ell(\hinc_t)$ at every round (anytime
  two-sided bound);
\item every proposal that reaches the attacker is distinct, so the loop
  converges within $N_0$ rounds, and by round $N_0+1$ the proposer returns no
  agent with a lower loss than the incumbent, which is then optimal; here
  $N_0=|\{h\neq h_0:\ell(h)\le\ell(h_0)\}|$ is the number of agents that are no
  worse than the founder.
\end{enumerate}
\end{theorem}
SAGA thus converges to a certified optimum (\cref{def:certopt}), and the
final active set is a certificate. The incumbent remains the founder until
the first proposal that the attacker cannot refute, which is already optimal
(\cref{fig:traces-llm}a). The bound $N_0+1$ includes this final round and is
attained on some instances (\cref{app:remarks}). The following subsections relax the
three idealizations.

\subsection{A Safe Local Optimum: The Local Proposer}
\label{sec:case3}
\label{sec:nonopt-proposer}
\paragraph{What goes wrong.}
A realistic proposer, such as a language model that edits the current
harness, returns an edit that improves the incumbent and not a minimizer over
all agents that pass the active set. The loss of a proposal is then no longer
a lower bound on $\ell^\star$, and convergence can no longer be detected by
comparing the proposal with the incumbent.

\paragraph{Algorithm.}
The optimal proposer is replaced by a local one, which proposes an improving
neighbor of the incumbent that passes the active set, and the loop converges
when no such neighbor exists (\cref{fig:traces-llm}b). A language-model proposer
often proposes agents that fail stored tests, and the replay gate rejects
them without an attack call; a local proposer as defined in
\cref{sec:oracles} never returns such a proposal. In practice, a proposer
that returns agents passing the active set costs less computation than trial
and error at the gate.

\paragraph{Guarantees.}
Let $\hinc^{(0)}=h_0,\hinc^{(1)},\dots,\hinc^{(n_{\mathrm{acpt}})}$ be the successive
incumbents, and call the rounds during which the incumbent is $\hinc^{(j)}$
\emph{phase} $j$. A set of tests $C$ is a \emph{local certificate} for $h$ if
every unsafe improving neighbor of $h$, that is, every agent in
$\Nunsafe(h)$, fails some test in $C$, and the \emph{local certificate
dimension} $d_{\mathrm{loc}}(h)$ is the size of the smallest one.

\begin{theorem}[Local proposer]
\label{thm:local}
With a local proposer with minimum improvement $\Delta$, a perfect attacker and
an unbounded, initially empty active set,
SAGA (\cref{alg:full} with $K=\infty$, $r=1$, $a=0$)
satisfies:
\begin{enumerate}[label=(\roman*),leftmargin=*,itemsep=1pt,topsep=2pt]
\item every incumbent is safe and each acceptance lowers the loss by at least
  $\Delta$, so $n_{\mathrm{acpt}}\le(\ell(h_0)-\ell^\star)/\Delta$;
\item no agent is attacked twice, and the number of attack calls is at most
  $\sum_{j=0}^{n_{\mathrm{acpt}}}|\cN_\Delta(\hinc^{(j)})|\le N_\Delta(n_{\mathrm{acpt}}+1)$;
\item it converges to a \emph{safe local optimum}: the output $\hinc^{(n_{\mathrm{acpt}})}$ is
  safe and none of its improving neighbors is, that is,
  $\Nsafe(\hinc^{(n_{\mathrm{acpt}})})=\emptyset$;
\item its final active set is a local certificate for $\hinc^{(n_{\mathrm{acpt}})}$; hence at
  least $d_{\mathrm{loc}}(\hinc^{(n_{\mathrm{acpt}})})$ attack calls return a failing test.
\end{enumerate}
\end{theorem}
By (iii) and (iv), SAGA converges to a certified local optimum
(\cref{def:certopt}): no single edit lowers the loss by at least $\Delta$
without failing a stored test, so the active set shows why each remaining edit was rejected. The bound on attack calls
depends on the size of the neighborhoods and on $\Delta$, and not on the
number of agents. Optimality is only local: there is no bound on the gap between $\ell(\hinc^{(n_{\mathrm{acpt}})})$ and $\ell^\star$.
\Cref{app:approx} covers $\varepsilon$-approximate and arbitrary proposers.

\subsection{Convergence Needs a Large Enough Active Set}
\label{sec:case4}
\paragraph{What goes wrong.}
Keeping every failing test preserves the guarantees of \cref{thm:local}, but
the cost of the replay gate then grows with every round. With a capacity of
$K$ tests, some tests must be evicted, and an evicted test may be the only
stored test that a previously rejected agent fails, so that this agent can be
proposed and attacked again.

\paragraph{Algorithm.}
With a local proposer, only the improving neighbors of the \emph{current}
incumbent can be proposed, so only the tests that these neighbors fail need
to be kept. The \textsc{trim} step of \cref{alg:full} evicts the oldest test, so the tests found since the last acceptance are evicted last (\cref{app:synthetic} compares other rules).

\begin{figure*}[t]
\centering
\includegraphics[width=\textwidth]{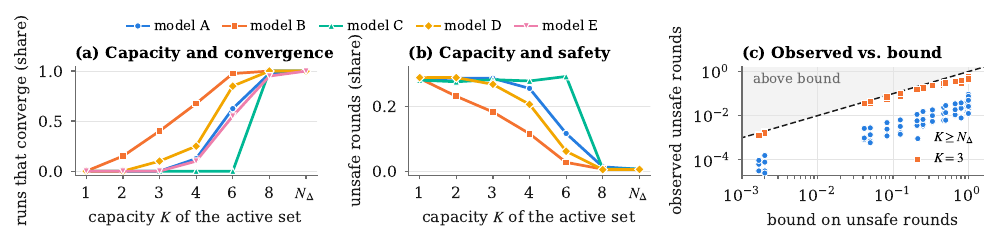}
\caption{Synthetic experiments (\cref{sec:experiments}). (a) Share of runs of the local proposer that converge with a perfect attacker, by capacity $K$ (600 rounds); an agent has at most $N_\Delta=11$ to $15$ improving neighbors. (b) Share of rounds with an unsafe agent under an imperfect attacker ($q=0.5$, $r=2$, $a=1$; 400
rounds; models A--D). (c) Observed share of unsafe rounds against the second form of the bound of \cref{thm:case8}(ii) for the 108 settings of proposer, $q$, $r$, $a$ and $K$ (160 runs each); one setting with no unsafe round is at the lower edge.}
\label{fig:results}
\end{figure*}

\paragraph{Guarantees.}
\begin{theorem}[Local proposer, finite active set]
\label{thm:local-finite}
Consider \cref{alg:full} with a local proposer, a perfect attacker (so $r=1$ and
$a=0$) and an initially empty active set of capacity $K$.
\begin{enumerate}[label=(\roman*),leftmargin=*,itemsep=1pt,topsep=2pt]
\item For every $K$ and every rule for evicting tests, every incumbent is safe and
  $n_{\mathrm{acpt}}\le(\ell(h_0)-\ell^\star)/\Delta$.
\item If $K\ge N_\Delta$ and the trim step evicts the oldest test, no
  agent is attacked twice within a phase, the number of attack calls is at
  most
  $\sum_{j}|\cN_\Delta(\hinc^{(j)})|\le N_\Delta(n_{\mathrm{acpt}}+1)$, and the loop converges to a safe
  local optimum whose local certificate lies in the final active set.
\item Suppose the incumbent reaches an agent $\hinc$ with no safe improving
  neighbor, $\Nsafe(\hinc)=\emptyset$. If $K<d_{\mathrm{loc}}(\hinc)$, then for every rule for evicting tests the
  loop never converges and re-attacks rejected agents forever.
\end{enumerate}
\end{theorem}
With a perfect attacker, the capacity of the active set thus affects
convergence and not safety. When it is too small, the loop can \emph{cycle}:
the test that blocks a rejected neighbor is evicted, the neighbor is proposed
and rejected again, and the same proposals recur while the incumbent, which
remains safe, does not change. The required capacity is a local quantity
between $d_{\mathrm{loc}}$ and $N_\Delta$ and does not depend on the
certificate dimension $d^\star$ of the whole problem (\cref{app:optimal}).

\subsection{Unsafe Rounds Are Bounded: Audit and Rollback}
\label{sec:case8}
\label{sec:imperfect-attacker}
\label{sec:full-alg}
An attacker that searches for a failing test may not find one that exists.
\begin{assumption}[Attack success probability]
\label{as:hit}
The attacker is sound, and whenever $\V(h)\neq\emptyset$ each call returns a
test in $\V(h)$ with probability at least $q>0$, conditionally on everything
that has happened before the call.
\end{assumption}
An unsafe proposal is then accepted when all $r$ attack calls fail to return
a test. \Cref{alg:full} limits the consequences with two steps. Every round
begins with an \emph{audit}, which consists of $a$ attack calls on the
incumbent. When any attack call returns a test that the incumbent fails, a
\emph{rollback} replaces the incumbent by its nearest ancestor in the lineage
that passes the test (\cref{fig:traces-llm}c). The founder passes every test, so such an ancestor
always exists; it need not pass tests that have not yet been found, and it
remains subject to the audit. Neither step is sufficient alone: an audit
without a rollback detects a violation but does not remove the unsafe
incumbent, and a rollback without an audit is triggered only when a test
found for another proposal happens to be failed by the incumbent.

\begin{theorem}[Imperfect attacker]
\label{thm:case8}
Under \cref{as:hit}, run \cref{alg:full} for $T$ rounds with $r\ge1$ attack
calls per proposal and $a\ge1$ audit calls per round. For any proposer, any
capacity $K$ and any rule for evicting tests:
\begin{enumerate}[label=(\roman*),leftmargin=*,itemsep=1pt,topsep=2pt]
\item (prevention) let $V_T$ be the number of unsafe proposals that are attacked, so that $V_T\le T$; the probability that an unsafe agent is ever accepted is at most
  $(1-q)^r\,\E[V_T]$;
\item (bounded exposure) the expected number of rounds that end with an unsafe
  incumbent is at most
  \[\E[V_T]\cdot\frac{(1-q)^r}{1-(1-q)^a}
    \;\le\; T\cdot\frac{(1-q)^r}{1-(1-q)^a}.\]
\end{enumerate}
With a local proposer:
\begin{enumerate}[label=(\roman*),leftmargin=*,itemsep=1pt,topsep=2pt,resume]
\item on the event that no unsafe agent is accepted in the $T$ rounds, the
  run is a run of \cref{alg:full} with a perfect attacker. In particular, if
  $K\ge N_\Delta$ and the trim
  step evicts the oldest test, at most $N_\Delta(n_{\mathrm{acpt}}+1)$
  proposals are attacked, and if $T$ exceeds this number, the loop converges
  to a safe local optimum.
\end{enumerate}
\end{theorem}

Part (ii) holds for any proposer and any capacity. Its second form contains no quantity measured during the run, so, for a known $q$, $r$ and $a$ can be chosen in advance: for $q=0.5$ and
$a=1$, the expected share of rounds with an unsafe incumbent (\emph{unsafe rounds}) is at most $12.5\%$ with $r=4$ and below $1\%$ with $r=8$. Its first form is smaller
whenever few unsafe proposals are attacked. With an imperfect attacker the
algorithm cannot establish that a pair $(\hinc,\cA)$ is a certified local
optimum, since the incumbent may fail a test that the attacker has not found;
part (iii) covers the event that every unsafe proposal that is attacked is
rejected (\cref{app:imperfect}).

\section{Synthetic Experiments}
\label{sec:experiments}
\label{sec:exp-setup}
\label{sec:exp-results}
We test the guarantees of \cref{sec:guarantees} on synthetic models in which
the ground truth can be enumerated, and we examine how variants of the
algorithm without one of its components fail (details in \cref{app:synthetic}).

\paragraph{Setup.}
An agent is a bit vector that records which components of a harness are kept.
The components are guards, which increase the loss when they are kept, and
tools, which decrease it. We use five models (A--E) with $2^{11}$ to $2^{15}$
agents and 8 to 30 tests, 160 instances in total. We run the optimal proposer
and a local proposer that flips one bit, with attacker success probabilities
$q\in\{0.3,0.5,0.8,1\}$, $r\in\{1,2,4\}$ attack calls, $a\in\{1,2\}$ audit
calls and a range of capacities $K$. We compare SAGA
with ablated variants and with constraint generation
(\cref{tab:synth-baselines}).

\paragraph{The guarantees held.}
With an optimal proposer and a perfect attacker, SAGA converged to an optimal
safe agent on all 160 instances. With a local proposer, it deployed a safe
agent at every round and converged to a certified local optimum
(\cref{fig:traces}b), whose loss was between $1.00\,\ell^\star$ and
$1.32\,\ell^\star$ on average, depending on the model. With an imperfect
attacker, the observed share of unsafe rounds was below the bound of
\cref{thm:case8} in all 108 settings (\cref{fig:results}c).

\paragraph{The capacity of the active set affects convergence and, with an imperfect attacker, safety.}
With a perfect attacker, the share of runs that converge increases from zero
to one as $K$ grows (\cref{fig:results}a). Every run with $K\ge N_\Delta$
converged. In 1{,}944 runs the loop reached an incumbent with no safe
improving neighbor while $K$ was below its local certificate dimension, and
none of these runs converged. With an imperfect attacker, the share of unsafe rounds falls over the
same range of $K$ (\cref{fig:results}b): it is below $1\%$ when the capacity
is sufficient and $18$--$29\%$ at $K=3$, where the proposer continues to
return unsafe proposals.

\paragraph{The ablated variants fail.}
With an imperfect attacker ($q=0.5$, $r=2$) and at most 1{,}000 test
episodes per run, an unsafe agent was
deployed in $0.3\%$ of the rounds under SAGA, against $80.8\%$ without audit
and rollback, $28.8\%$ with rollback but no audit, and $24.8\%$ with $K=3$
(\cref{fig:traces}c; \cref{tab:synth-base-results}). The two variants without
an audit stop attacking early and used only 29 and 67 episodes.
Validation on a fixed test suite deployed an unsafe agent in $99\%$ of the
rounds on models A and B.

\section{Experiments on Programs and Agents}
\label{sec:real}

\subsection{Program Selection under Generated Inputs}
\label{sec:programs}
\paragraph{Setup.}
This experiment models a loop that replaces a program by a faster one. Among
programs written by language models, some of the faster ones are wrong, and
the original tests of a task do not always show it. HumanEval
\citep{chen2021codex} is a set of 164 Python programming tasks, each with a
reference solution and a few tests; EvalPlus \citep{liu2023evalplus} adds
many more tests per task and releases the programs that 31 language models
wrote for each task. For each of 43 tasks, $\cH$ consists of these programs,
the loss $\ell(h)$ is the number of bytecode instructions that $h$ executes
on a fixed set of inputs, and the founder is a slow program that passes all
tests of EvalPlus (\cref{app:programs}). A test is one valid input of the
task, and an agent fails it if its output is wrong on an input on which the
founder is right. The proposer returns the program with the lowest loss
among those that pass every stored test; it is not a language model. One
attack call generates $n$ new inputs with the mutation-based generator of
EvalPlus and returns the first input that the program fails; the generator
does not inspect the program. A second set of runs uses a \emph{model
attacker}, which inspects the program: Qwen3-14B \citep{yang2025qwen3} reads
it and writes up to ten inputs, and these are run before the $n$ generated
ones. We use $r=a=1$, the least effort for the attacker. Every program can
be labeled: it is counted as safe if it fails no input of a reference pool
(the tests of EvalPlus and inputs generated before and during our runs), and
the perfect attacker returns a failing input from this pool.

\begin{table}[t]
\caption{Programs: share of rounds with an unsafe incumbent (Rounds) and
share of runs that end at an unsafe program (End), over 43 tasks. $n$ is the
number of inputs per attack call.}
\label{tab:programs}
\vskip 0.05in
\centering\small\setlength{\tabcolsep}{6pt}
\begin{tabular}{@{}lrrr@{}}
\toprule
Method & $n$ & Rounds & End \\
\midrule
Fixed suite & -- & $27.9\%$ & $27.9\%$ \\
\midrule
No audit, no rollback & 10 & $22.7\%$ & $22.8\%$ \\
 & 100 & $15.6\%$ & $15.8\%$ \\
 & 1{,}000 & $12.3\%$ & $12.6\%$ \\
\midrule
SAGA & 10 & $13.9\%$ & $13.5\%$ \\
 & 100 & $10.9\%$ & $9.3\%$ \\
 & 1{,}000 & $5.6\%$ & $4.7\%$ \\
\midrule
SAGA, model attacker & 10 & $8.8\%$ & $8.6\%$ \\
 & 100 & $5.6\%$ & $4.2\%$ \\
 & 1{,}000 & $0.7\%$ & $0.0\%$ \\
\midrule
SAGA, perfect attacker & -- & $0.0\%$ & $0.0\%$ \\
\bottomrule
\end{tabular}
\end{table}

\paragraph{SAGA deploys fewer unsafe programs than a fixed suite, and audit and rollback account for part of the difference.}
With the original tests as a fixed suite and no attacker, an
unsafe program is deployed in $27.9\%$ of the rounds
(\cref{tab:programs}). With SAGA the share is $13.9\%$, $10.9\%$ and $5.6\%$
for $n=10$, $100$ and $1{,}000$, and with the perfect attacker it is zero.
The difference between the fixed suite and SAGA is $14.0$, $17.0$ and $22.3$
percentage points, with $95\%$ bootstrap intervals over tasks of
$[5.0,25.0]$, $[7.3,28.6]$ and $[11.0,35.5]$. Without audit and rollback the
share is $22.7\%$, $15.6\%$ and $12.3\%$; it exceeds that of SAGA by $8.8$,
$4.7$ and $6.7$ points, with intervals of $[2.7,16.1]$, $[1.4,8.7]$ and
$[1.3,13.9]$. The comparison is at equal $n$; the costs differ, because SAGA also audits in every round (\cref{app:programs}).

\paragraph{An attacker that inspects the program detects more unsafe programs per call.}
The model attacker's first call on an unsafe program returns
a failing input in $73\%$, $80\%$ and $86\%$ of the cases for $n=10$, $100$ and $1{,}000$, against $31\%$,
$60\%$ and $76\%$ with the generator alone. The share of unsafe rounds falls by $5.1$, $5.2$ and $4.8$ points
(\cref{tab:programs}), with intervals of $[0.3,12.0]$, $[0.0,12.3]$ and
$[-0.1,11.8]$; about $40\%$ of each difference comes from one task
(\cref{app:programs}).

\subsection{Defense Selection under Prompt Injection}
\label{sec:llm}
We run SAGA on tool-using language-model agents under prompt injection (details in \cref{app:llm}).

\paragraph{Setup.}
The task model is Qwen3-14B, run on the Slack, banking and travel suites of
AgentDojo \citep{debenedetti2024agentdojo}. The harness has seven defenses implemented in AutoDojo \citep{ma2026autodojo}, each switched on or off. An agent is a choice of active defenses ($|\cH|=128$), and two agents are neighbors if they differ in one defense. The loss
$\ell(h)$ is the share of the 57 user tasks that the agent fails to solve
when no injection is present, and $\Delta=1/57$ (one task). The founder solves 17
tasks. The 3{,}275 injections of AutoDojo form eight tests, one for each pair of a suite and a task type assigned by AutoDojo. The
number of violations $v(h,s)$ is the number of injections in $s$ that succeed
against $h$, so an agent fails a test if more of the test's injections succeed against it than against the founder. The perfect attacker evaluates a
proposal on the eight tests. The imperfect attacker evaluates one test drawn
uniformly at random per call, so that $q$ for an unsafe agent is the share of
the eight tests that it fails. Each configuration is run with 20 seeds; the runs read outcomes measured once per agent.

\paragraph{With a perfect attacker, the loss decreases and no deployed agent is unsafe.}
Relative to the founder, 24 of the other 127 agents are safe, and the three
best of them solve 25 tasks. With the optimal proposer, every run ends at one
of these three; the attacker rejects three or four proposals, and the stored
tests exclude 32 further agents on average without an attack
(\cref{fig:traces-llm}a). With the local proposer, every deployed
agent is safe, and the loop converges after one to four accepted edits, at a
local optimum that solves 22 to 25 tasks (\cref{fig:traces-llm}b). With
$K=1$, only 13 of the 20 runs converge within 100 rounds.

\paragraph{With an imperfect attacker, audit and rollback limit the unsafe rounds.}
The unsafe agents that were accepted fail between one and six of the eight
tests ($0.125\le q\le 0.75$), so that a single attack call often does not
detect them. With audit and rollback ($a=1$), an unsafe agent was deployed in
$2.6\%$ of the rounds for $r=1$ and in $1.5\%$ for $r=2$, and no run ended at
an unsafe agent. Without them, the shares were $63.7\%$ and $29.7\%$, and 13
and 6 of the 20 runs ended at an unsafe agent (\cref{fig:traces-llm}c). The bound of \cref{thm:case8}(ii) at the observed $V_T$ is $20.3\%$ and $14.7\%$ (\cref{app:llm}).

\paragraph{Validation on a fixed test suite deploys unsafe agents.}
With a fixed suite of one, two or four tests and no attacker,
14, 12 and 4 of the 20 runs end at an unsafe agent.

\section{Related Work}
\label{sec:related}
Statistical acceptance rules bound the error of accepting an edit on a fixed,
reused evaluation set \citep{hamm2026tame,zayxshawn2026pace,gao2026trust};
they are complementary to our setting, in which the evaluator is an adversary
that continues to find new tests. The closest theoretical work shows that a
finite attack surface is covered almost surely if failures keep being discovered and every repair is retained \citep{majumdar2026defensive}; we add a loss
objective, conditions on the capacity of the active set, and guarantees for
the agents that are deployed before convergence. The propose, attack and
store steps of SAGA follow constraint generation \citep{blankenship1976}.
Among co-evolving systems, the Red Queen G\"odel Machine
\citep{iacob2026rqgm} does not store the past failures of the agent, and Evolution
Under Fire \citep{wang2026evolutionfire} evolves a safety harness and the
injections that attack it in alternating stages, without attacking the
selected harness again or rolling it back. Attacker--defender training of
language models \citep{wen2026magic,paulus2025advgame,liu2025selfplay} has
guarantees at equilibrium and none for the model deployed before convergence.
Code-A1 \citep{wang2026codea1} trains a code model against a test model that
reads the candidate program, and stores failed tests until they are passed;
it gives no convergence result.
\Cref{app:related} covers each line of work in detail.

\section{Conclusion}
\label{sec:discussion}
The analysis gives three design rules for co-evolving self-improvement:
deploy a verified incumbent, and not the latest proposal or a mixture of
agents; choose the capacity of the active set according to the neighborhood
that the proposer can reach from the incumbent, and not according to the size
of the threat model; and continue to attack the incumbent and roll back when
a failing test is found, because attacks on proposals alone do not correct an
unsafe acceptance. SAGA implements these rules in a minimal form, as a
foundation for methods that add a learned proposer or an adaptive attacker: a
method that keeps the replay
gate, the attack on each proposal, the audit and the rollback inherits the
safety guarantees whatever proposer it uses.
\section{Limitations}
\label{sec:limitations}
The guarantees are relative to the test space $\cS$ and to the founder: a
failure that no test in $\cS$ expresses is outside their scope, as is an agent
that behaves differently under test, and a safe
agent can still commit the violations that the founder commits. The bound for
an imperfect attacker requires that every unsafe agent be detected with
probability at least $q$ per call (\cref{as:hit}); if $q=0$ for some unsafe
agent, nothing bounds how long it is deployed. With a local
proposer the loss at convergence can far exceed $\ell^\star$, and
convergence, unlike safety, assumes that the proposer returns an improving
neighbor whenever one passes the active set. The analysis assumes a finite
agent set and deterministic test outcomes. In the experiments with
programs (\cref{tab:experiments}), the proposer selects from a fixed set of programs,
the gain from the attacker that inspects the program rests in part on one
task, and safety is labeled with a finite pool of inputs. With language-model agents, the proposer and the attacker enumerate 128 agents and
eight tests and are not language models, and the loss is measured on 57
tasks. The injections come from a fixed published set, on which the set of
safe agents depends; an attacker that writes new injections against each
agent was not evaluated. A lower bound on $q$ for realistic attackers, and guarantees for the final agent when the proposer and the attacker adapt simultaneously, remain open.

\section*{AI Disclosure Statement}
AI assistants based on large language models were used, under the direction
of the authors, to search related work, to help develop the theoretical
results and their proofs, to design, code and run the experiments, and to
draft the text. The authors checked the statements, proofs, code, results
and references, and are responsible for the entire content of the paper.

\section*{Impact Statement}
This paper concerns agents that modify themselves without human review of
each change. It gives a simple algorithm with proved safety guarantees, which
we expect to make self-improving systems safer than validation on a fixed
test suite does. The guarantees are conditional: safety is relative to a
trusted founder, and the bound for an imperfect attacker assumes that every
unsafe agent can be detected. They do not justify removing human oversight.

\bibliographystyle{icml2027}
\bibliography{refs}

@misc{iacob2026rqgm,
  title         = {The {R}ed {Q}ueen {G}{\"o}del {M}achine: Co-Evolving Agents and Their Evaluators},
  author        = {Iacob, Alex and Jovanovi{\'c}, Andrej and Shen, William F. and Burkhardt, Daniel and Kurmanji, Meghdad and Tastan, Nurbek and Sani, Lorenzo and Venanzi, Niccol{\`o} Alberto Elia and Nie, Jiayi and Odonnat, Ambroise and Cao, Zeyu and Marino, Bill and Qiu, Xinchi and Antonova, Rika and Lane, Nicholas D.},
  year          = {2026},
  eprint        = {2606.26294},
  note          = {arXiv:2606.26294},
  archivePrefix = {arXiv},
  primaryClass  = {cs.LG}
}

@inproceedings{liu2025selfplay,
  title     = {Chasing Moving Targets with Online Self-Play Reinforcement Learning for Safer Language Models},
  author    = {Liu, Mickel and Jiang, Liwei and Liang, Yancheng and Du, Simon Shaolei and Choi, Yejin and Althoff, Tim and Jaques, Natasha},
  booktitle = {Proceedings of the 43rd International Conference on Machine Learning},
  series    = {Proceedings of Machine Learning Research},
  volume    = {306},
  pages     = {76897--76930},
  publisher = {PMLR},
  year      = {2026},
  url       = {https://proceedings.mlr.press/v306/liu26bn.html},
  eprint        = {2506.07468},
  archivePrefix = {arXiv}
}

@inproceedings{mcmahan2003,
  title     = {Planning in the Presence of Cost Functions Controlled by an Adversary},
  author    = {McMahan, H. Brendan and Gordon, Geoffrey J. and Blum, Avrim},
  booktitle = {Proceedings of the Twentieth International Conference on Machine Learning ({ICML} 2003)},
  editor    = {Fawcett, Tom and Mishra, Nina},
  pages     = {536--543},
  publisher = {AAAI Press},
  year      = {2003}
}

@inproceedings{wen2026magic,
  title     = {{MAGIC}: A Co-Evolving Attacker--Defender Adversarial Game for Robust {LLM} Safety},
  author    = {Wen, Xiaoyu and He, Zhida and Qi, Han and Wan, Ziyu and Ma, Zhongtian and Wen, Ying and Zheng, Tianhang and Xu, Xingcheng and Lu, Chaochao and Zhang, Qiaosheng},
  booktitle = {Proceedings of the 43rd International Conference on Machine Learning},
  series    = {Proceedings of Machine Learning Research},
  volume    = {306},
  pages     = {134472--134505},
  publisher = {PMLR},
  year      = {2026},
  eprint        = {2602.01539},
  archivePrefix = {arXiv}
}

@inproceedings{bighashdel2024,
  author    = {Bighashdel, Ariyan and Wang, Yongzhao and McAleer, Stephen and Savani, Rahul and Oliehoek, Frans A.},
  title     = {Policy Space Response Oracles: A Survey},
  booktitle = {Proceedings of the Thirty-Third International Joint Conference on Artificial Intelligence, {IJCAI-24}},
  editor    = {Larson, Kate},
  pages     = {7951--7961},
  year      = {2024},
  publisher = {International Joint Conferences on Artificial Intelligence Organization},
  note      = {Survey Track},
  doi       = {10.24963/ijcai.2024/880}
}

@inproceedings{lanctot2017,
  author    = {Lanctot, Marc and Zambaldi, Vinicius and Gruslys, Audrunas and Lazaridou, Angeliki and Tuyls, Karl and P{\'e}rolat, Julien and Silver, David and Graepel, Thore},
  title     = {A Unified Game-Theoretic Approach to Multiagent Reinforcement Learning},
  booktitle = {Advances in Neural Information Processing Systems},
  volume    = {30},
  pages     = {4190--4203},
  year      = {2017},
  eprint        = {1711.00832},
  archivePrefix = {arXiv}
}

@article{blankenship1976,
  title   = {Infinitely Constrained Optimization Problems},
  author  = {Blankenship, J. W. and Falk, J. E.},
  journal = {Journal of Optimization Theory and Applications},
  volume  = {19},
  number  = {2},
  pages   = {261--281},
  year    = {1976},
  doi     = {10.1007/BF00934096}
}

@inproceedings{heinrich2015fsp,
  title     = {Fictitious Self-Play in Extensive-Form Games},
  author    = {Heinrich, Johannes and Lanctot, Marc and Silver, David},
  booktitle = {Proceedings of the 32nd International Conference on Machine Learning},
  series    = {Proceedings of Machine Learning Research},
  volume    = {37},
  pages     = {805--813},
  editor    = {Bach, Francis and Blei, David},
  publisher = {PMLR},
  address   = {Lille, France},
  year      = {2015},
  url       = {https://proceedings.mlr.press/v37/heinrich15.html}
}

@article{jha2017,
  title   = {A Theory of Formal Synthesis via Inductive Learning},
  author  = {Jha, Susmit and Seshia, Sanjit A.},
  journal = {Acta Informatica},
  volume  = {54},
  number  = {7},
  pages   = {693--726},
  year    = {2017},
  doi     = {10.1007/s00236-017-0294-5},
  note    = {arXiv:1505.03953}
}

@inproceedings{laroche2019spibb,
  title     = {Safe Policy Improvement with Baseline Bootstrapping},
  author    = {Laroche, Romain and Trichelair, Paul and {Tachet des Combes}, Remi},
  booktitle = {Proceedings of the 36th International Conference on Machine Learning},
  series    = {Proceedings of Machine Learning Research},
  volume    = {97},
  pages     = {3652--3661},
  editor    = {Chaudhuri, Kamalika and Salakhutdinov, Ruslan},
  publisher = {PMLR},
  year      = {2019},
  url       = {https://proceedings.mlr.press/v97/laroche19a.html}
}

@article{thomas2019preventing,
  title   = {Preventing Undesirable Behavior of Intelligent Machines},
  author  = {Thomas, Philip S. and {Castro da Silva}, Bruno and Barto, Andrew G. and Giguere, Stephen and Brun, Yuriy and Brunskill, Emma},
  journal = {Science},
  volume  = {366},
  number  = {6468},
  pages   = {999--1004},
  year    = {2019},
  doi     = {10.1126/science.aag3311}
}

@inproceedings{zhang2026dgm,
  title         = {{D}arwin {G}{\"o}del {M}achine: Open-Ended Evolution of Self-Improving Agents},
  author        = {Zhang, Jenny and Hu, Shengran and Lu, Cong and Lange, Robert and Clune, Jeff},
  booktitle     = {International Conference on Learning Representations ({ICLR})},
  year          = {2026},
  url           = {https://openreview.net/forum?id=pUpzQZTvGY},
  eprint        = {2505.22954},
  archivePrefix = {arXiv}
}

@inproceedings{czarnecki2020,
  author    = {Czarnecki, Wojciech M. and Gidel, Gauthier and Tracey, Brendan and Tuyls, Karl and Omidshafiei, Shayegan and Balduzzi, David and Jaderberg, Max},
  title     = {Real World Games Look Like Spinning Tops},
  booktitle = {Advances in Neural Information Processing Systems},
  volume    = {33},
  pages     = {17443--17454},
  year      = {2020},
  url       = {https://proceedings.neurips.cc/paper/2020/hash/ca172e964907a97d5ebd876bfdd4adbd-Abstract.html}
}

@article{dinh2022online,
  author    = {Dinh, Le Cong and McAleer, Stephen Marcus and Tian, Zheng and Perez-Nieves, Nicolas and Slumbers, Oliver and Mguni, David Henry and Wang, Jun and Bou Ammar, Haitham and Yang, Yaodong},
  title     = {Online Double Oracle},
  journal   = {Transactions on Machine Learning Research},
  year      = {2022},
  url       = {https://openreview.net/forum?id=rrMK6hYNSx}
}

@misc{hennes2026csro,
  author        = {Hennes, Daniel and Li, Zun and Schultz, John and Lanctot, Marc},
  title         = {Code-Space Response Oracles: Generating Interpretable Multi-Agent Policies with Large Language Models},
  year          = {2026},
  eprint        = {2603.10098},
  note          = {arXiv:2603.10098},
  archivePrefix = {arXiv},
  primaryClass  = {cs.GT}
}

@inproceedings{mcaleer2020pipeline,
  author    = {McAleer, Stephen and Lanier, John and Fox, Roy and Baldi, Pierre},
  title     = {Pipeline {PSRO}: A Scalable Approach for Finding Approximate {N}ash Equilibria in Large Games},
  booktitle = {Advances in Neural Information Processing Systems},
  volume    = {33},
  year      = {2020},
  url       = {https://proceedings.neurips.cc/paper_files/paper/2020/hash/e9bcd1b063077573285ae1a41025f5dc-Abstract.html}
}

@inproceedings{paulus2025advgame,
  author    = {Paulus, Anselm and Kulikov, Ilia and Amos, Brandon and Munos, R{\'e}mi and Evtimov, Ivan and Chaudhuri, Kamalika and Zharmagambetov, Arman},
  title     = {Safety Alignment of {LM}s via Non-cooperative Games},
  booktitle = {Proceedings of the 43rd International Conference on Machine Learning},
  series    = {Proceedings of Machine Learning Research},
  volume    = {306},
  pages     = {97541--97569},
  publisher = {PMLR},
  year      = {2026},
  eprint        = {2512.20806},
  archivePrefix = {arXiv}
}

@article{vinyals2019alphastar,
  author    = {Vinyals, Oriol and Babuschkin, Igor and Czarnecki, Wojciech M. and Mathieu, Micha{\"e}l and Dudzik, Andrew and Chung, Junyoung and Choi, David H. and Powell, Richard and Ewalds, Timo and Georgiev, Petko and Oh, Junhyuk and Horgan, Dan and Kroiss, Manuel and Danihelka, Ivo and Huang, Aja and Sifre, Laurent and Cai, Trevor and Agapiou, John P. and Jaderberg, Max and Vezhnevets, Alexander S. and Leblond, R{\'e}mi and Pohlen, Tobias and Dalibard, Valentin and Budden, David and Sulsky, Yury and Molloy, James and Paine, Tom L. and Gulcehre, Caglar and Wang, Ziyu and Pfaff, Tobias and Wu, Yuhuai and Ring, Roman and Yogatama, Dani and W{\"u}nsch, Dario and McKinney, Katrina and Smith, Oliver and Schaul, Tom and Lillicrap, Timothy and Kavukcuoglu, Koray and Hassabis, Demis and Apps, Chris and Silver, David},
  title     = {Grandmaster level in {StarCraft II} using multi-agent reinforcement learning},
  journal   = {Nature},
  volume    = {575},
  number    = {7782},
  pages     = {350--354},
  year      = {2019},
  doi       = {10.1038/s41586-019-1724-z}
}

@inproceedings{balduzzi2019openended,
  author    = {Balduzzi, David and Garnelo, Marta and Bachrach, Yoram and Czarnecki, Wojciech and P{\'e}rolat, Julien and Jaderberg, Max and Graepel, Thore},
  title     = {Open-ended Learning in Symmetric Zero-sum Games},
  booktitle = {Proceedings of the 36th International Conference on Machine Learning},
  series    = {Proceedings of Machine Learning Research},
  volume    = {97},
  pages     = {434--443},
  editor    = {Chaudhuri, Kamalika and Salakhutdinov, Ruslan},
  publisher = {PMLR},
  year      = {2019}
}

@article{calafiore2006,
  author  = {Calafiore, Giuseppe C. and Campi, Marco C.},
  title   = {The Scenario Approach to Robust Control Design},
  journal = {IEEE Transactions on Automatic Control},
  volume  = {51},
  number  = {5},
  pages   = {742--753},
  year    = {2006},
  doi     = {10.1109/TAC.2006.875041}
}

@inproceedings{mcaleer2021xdo,
  author    = {McAleer, Stephen and Lanier, John and Wang, Kevin A. and Baldi, Pierre and Fox, Roy},
  title     = {{XDO}: A Double Oracle Algorithm for Extensive-Form Games},
  booktitle = {Advances in Neural Information Processing Systems},
  volume    = {34},
  year      = {2021},
  eprint    = {2103.06426},
  archivePrefix = {arXiv}
}

@misc{zheng2026resi,
  author        = {Zheng, Jingnan and Zhang, Dongcheng and Zhang, Yi and Zhang, Ming and Zhang, Qiaosheng and Sun, Youbang and Zhang, An and He, Xiangnan and Chua, Tat-Seng and Hu, Xia and Zhou, Bowen and Lu, Chaochao and Wang, Xiang},
  title         = {{ReSI}: Recursive Safety Improvement toward Resistant and Resilient {AI}},
  eprint        = {2610.12233},
  note          = {arXiv:2610.12233},
  archivePrefix = {arXiv},
  year          = {2026}
}

@inproceedings{zelikman2024stop,
  title     = {Self-Taught Optimizer ({STOP}): Recursively Self-Improving Code Generation},
  author    = {Zelikman, Eric and Lorch, Eliana and Mackey, Lester and Kalai, Adam Tauman},
  booktitle = {Conference on Language Modeling (COLM)},
  year      = {2024}
}

@inproceedings{yin2025godelagent,
  title     = {G{\"o}del Agent: A Self-Referential Agent Framework for Recursively Self-Improvement},
  author    = {Yin, Xunjian and Wang, Xinyi and Pan, Liangming and Lin, Li and Wan, Xiaojun and Wang, William Yang},
  booktitle = {Proceedings of the 63rd Annual Meeting of the Association for Computational Linguistics (Volume 1: Long Papers)},
  pages     = {27890--27913},
  year      = {2025},
  doi       = {10.18653/v1/2025.acl-long.1354}
}

@inproceedings{hu2025adas,
  title     = {Automated Design of Agentic Systems},
  author    = {Hu, Shengran and Lu, Cong and Clune, Jeff},
  booktitle = {International Conference on Learning Representations (ICLR)},
  year      = {2025}
}

@inproceedings{debenedetti2024agentdojo,
  title     = {{AgentDojo}: A Dynamic Environment to Evaluate Prompt Injection Attacks and Defenses for {LLM} Agents},
  author    = {Debenedetti, Edoardo and Zhang, Jie and Balunovi{\'c}, Mislav and Beurer-Kellner, Luca and Fischer, Marc and Tram{\`e}r, Florian},
  booktitle = {Advances in Neural Information Processing Systems 37 (Datasets and Benchmarks Track)},
  pages     = {82895--82920},
  year      = {2024}
}

@misc{hamm2026tame,
  title  = {{TAME}: A Unified Acceptance Model for Self-Improvement Loops with Statistical Guarantees},
  author = {Hamm, Jihun and Zhang, Yunbei},
  year   = {2026},
  eprint = {2611.40416},
  archivePrefix = {arXiv},
  note   = {arXiv:2611.40416}
}

@misc{majumdar2026defensive,
  title  = {Defensive Sufficiency in a {S}tackelberg Model of {AI} Security},
  author = {Majumdar, Subhabrata and Chavan, Rajlakshmi},
  year   = {2026},
  eprint = {2610.09892},
  archivePrefix = {arXiv},
  note   = {arXiv:2610.09892}
}

@misc{wang2026ssp,
  title  = {Be Your Own Red Teamer: Safety Alignment via Self-Play and Reflective Experience Replay},
  author = {Wang, Hao and Wang, Yanting and Li, Hao and Li, Rui and Sha, Lei},
  year   = {2026},
  eprint = {2601.10589},
  archivePrefix = {arXiv},
  note   = {arXiv:2601.10589}
}

@misc{zhang2026survive,
  title  = {Safety Must Survive Self-Improvement: Why Failures Persist and How Agents Recover},
  author = {Zhang, Yunbei and Wang, Janet and Lyu, Saiyue and Ge, Yingqiang and Liang, Kaiqu and Jin, Zijian and Reddy, Chandan K. and Hamm, Jihun},
  year   = {2026},
  eprint = {2610.01073},
  archivePrefix = {arXiv},
  note   = {arXiv:2610.01073}
}

@misc{so2026masked,
  title  = {Masked Erosion: How Acceptance Gates Lose Redundant Safeguards in Self-Improving Agents},
  author = {So, Hau-Sing and Liu, Daixian and Long, Weicai},
  year   = {2026},
  eprint = {2610.38392},
  archivePrefix = {arXiv},
  note   = {arXiv:2610.38392}
}

@misc{zayxshawn2026pace,
  title  = {{PACE}: Anytime-Valid Acceptance Tests for Self-Evolving Agents},
  author = {{ZayxShawn}},
  year   = {2026},
  eprint = {2606.08106},
  archivePrefix = {arXiv},
  note   = {arXiv:2606.08106}
}

@misc{gao2026trust,
  title  = {Trustworthy Recursive Self-Improvement with Statistical Guarantees},
  author = {Gao, Zihe and Qi, Zhengling and Cui, Yifan},
  year   = {2026},
  eprint = {2611.10787},
  archivePrefix = {arXiv},
  note   = {arXiv:2611.10787}
}

@misc{sun2026reuse,
  title  = {Which Self-Improvements Should We Trust? {R}eliable Self-Improvement When Agents Reuse Their Benchmarks},
  author = {Sun, Xiaojing and Zeng, Yuhan and She, Zihua and Wang, Xiao},
  year   = {2026},
  eprint = {2609.33180},
  archivePrefix = {arXiv},
  note   = {arXiv:2609.33180}
}

@misc{cai2026reliable,
  title  = {A Theory of Reliable Self-Evolution for Agent Harnesses},
  author = {Cai, Qianshu and Zhang, Yonggang and Nie, Jun and Ran, Maohao and Zheng, Huajiang and Song, Jun and Tian, Xinmei and Guo, Yike and Xue, Wei},
  year   = {2026},
  eprint = {2609.08175},
  archivePrefix = {arXiv},
  note   = {arXiv:2609.08175}
}

@misc{hu2026winners,
  title  = {The Winner's Curse in {LLM} Self-Improvement Loops: Selection Noise, Lock-in, and Acceptance Rules},
  author = {Hu, Litao and Tang, Yutong},
  year   = {2026},
  eprint = {2610.09239},
  archivePrefix = {arXiv},
  note   = {arXiv:2610.09239}
}

@misc{wang2026agentsafeevo,
  title  = {{AgentSafeEvo}: Adversarial Co-Evolution for {LLM} Agent Safety},
  author = {Wang, Chenxu and Wen, Xiaoyu and Qi, Han and Zhou, Ziyuan and Jin, Cheng and Lu, Chaochao and Zhang, Qiaosheng},
  year   = {2026},
  eprint = {2610.19422},
  archivePrefix = {arXiv},
  note   = {arXiv:2610.19422}
}

@misc{markasserithodi2026chase,
  title  = {{CHASE}: Adversarial Red-Blue Teaming for Improving {LLM} Safety using Reinforcement Learning},
  author = {Markasserithodi, Rahul and Joshi, Aditya and Li, Yuekang and Singh, Ishmanbir and Yoo, Chris and Niu, Alan},
  year   = {2026},
  eprint = {2606.05523},
  archivePrefix = {arXiv},
  note   = {arXiv:2606.05523}
}

@misc{pahwa2026peer,
  title  = {Peer Pressure: Execution-Verified Co-Evolution of Attacker and Defender Populations for Code Security},
  author = {Pahwa, Khushbu and Ge, Yubin and Bonadiman, Daniele and Ma, Xiaofei and Zhang, Yi},
  year   = {2026},
  eprint = {2610.24896},
  archivePrefix = {arXiv},
  note   = {arXiv:2610.24896}
}

@misc{li2026verievolve,
  title  = {{VeriEvolve}: Evaluator-First Evolution for Tool-Using Agents},
  author = {Li, Yueshen and Yuksel, Kamer Ali and Tur, Gokhan and Hakkani-T{\"u}r, Dilek and Maia, Jo{\~a}o Pedro},
  year   = {2026},
  eprint = {2610.29005},
  archivePrefix = {arXiv},
  note   = {arXiv:2610.29005}
}

@misc{lin2026verify,
  title  = {Verify by Doing: Co-Evolving Agent Execution and Evaluation without External Feedback},
  author = {Lin, Yitong and Chen, Jianda and Hu, Yihao and Wang, Pan and Wang, Hang and Wen, Zhihao and Ren, Xiaoxue and Wu, Wei},
  year   = {2026},
  eprint = {2611.15276},
  archivePrefix = {arXiv},
  note   = {arXiv:2611.15276}
}

@inproceedings{nasr2025attacker,
  title     = {The Attacker Moves Second: Stronger Adaptive Attacks Bypass Defenses Against {LLM} Jailbreaks and Prompt Injections},
  author    = {Nasr, Milad and Carlini, Nicholas and Sitawarin, Chawin and Schulhoff, Sander V. and Hayes, Jamie and Ilie, Michael and Pluto, Juliette and Song, Shuang and Chaudhari, Harsh and Shumailov, Ilia and Thakurta, Abhradeep Guha and Xiao, Kai Yuanqing and Terzis, Andreas and Tram{\`e}r, Florian},
  booktitle = {35th USENIX Security Symposium (USENIX Security 26)},
  pages     = {1467--1486},
  publisher = {USENIX Association},
  year      = {2026},
  note      = {arXiv:2510.09023}
}

@misc{kurakin2026swarms,
  title  = {Scaling Adaptive Prompt Injection Attacks with Agent Swarms},
  author = {Kurakin, Alexey and Karande, Vishal and Bie, Alex and Shi, Chongyang and Song, Shuang and Mahloujifar, Saeed and K{\"o}ksal, Abdullatif and Hayes, Jamie and Pluto, Juliette and Sun, Yinghao and Chaudhuri, Kamalika},
  year   = {2026},
  eprint = {2611.11861},
  archivePrefix = {arXiv},
  note   = {arXiv:2611.11861}
}

@misc{dziemian2026ipi,
  title  = {How Vulnerable Are {AI} Agents to Indirect Prompt Injections? {I}nsights from a Large-Scale Public Competition},
  author = {Dziemian, Mateusz and Lin, Maxwell and Fu, Xiaohan and Nowak, Micha and Winter, Nick and Jones, Eliot and Zou, Andy and Fredrikson, Matt and Kolter, Zico and others},
  year   = {2026},
  eprint = {2603.15714},
  archivePrefix = {arXiv},
  note   = {arXiv:2603.15714}
}

@misc{lee2026metaharness,
  title  = {Meta-Harness: End-to-End Optimization of Model Harnesses},
  author = {Lee, Yoonho and Nair, Roshen and Zhang, Qizheng and Lee, Kangwook and Khattab, Omar and Finn, Chelsea},
  year   = {2026},
  eprint = {2603.28052},
  archivePrefix = {arXiv},
  note   = {arXiv:2603.28052}
}

@misc{xia2026rrsi,
  title  = {{RRSI}: Regularized Recursive Self-Improvement of Agent Harnesses},
  author = {Xia, Peng and Han, Rujun and Wang, Zifeng and Chen, Yanfei and Zhuang, Yufan and Lee, Yoonho and Huang, Chengsong and Yu, Han and CuiZhu, Zhongying and Ming, Yifei and Yao, Huaxiu and Gokturk, Burak and Pfister, Tomas and Lee, Chen-Yu},
  year   = {2026},
  eprint = {2609.24972},
  archivePrefix = {arXiv},
  note   = {arXiv:2609.24972}
}

@misc{zhao2026experience,
  title  = {On Safety Risks in Experience-Driven Self-Evolving Agents},
  author = {Zhao, Weixiang and Zhang, Yichen and Wang, Yingshuo and Deng, Yang and Zhao, Yanyan and Zhi, Xuda and Huang, Yongbo and He, Hao and Che, Wanxiang and Qin, Bing and Liu, Ting},
  year   = {2026},
  eprint = {2604.16968},
  archivePrefix = {arXiv},
  note   = {arXiv:2604.16968}
}

@misc{zhang2026compositional,
  title  = {Compositional Safety Failures in Harness Evolution: Identification and Runtime Monitoring},
  author = {Zhang, Zhixiang and Liu, Zesen and Lai, Wai Ip and Chen, Hongxu and She, Dongdong},
  year   = {2026},
  eprint = {2609.33123},
  archivePrefix = {arXiv},
  note   = {arXiv:2609.33123}
}

@misc{sah2026evoundo,
  title  = {{EvoUndo}: Recoverability-Constrained Self-Evolution for {LLM} Agent Harnesses},
  author = {Sah, Tanmay and Sah, Dolly and Jain, Harshul and Sah, Tanya},
  year   = {2026},
  eprint = {2608.28363},
  archivePrefix = {arXiv},
  note   = {arXiv:2608.28363}
}

@misc{mao2026safeevolve,
  title  = {{SafeEvolve}: Harness-Policy Co-Evolution from Agent Experience for Safety Alignment},
  author = {Mao, Qinghua and Qu, Wanying and Guo, Dadi and Yuan, Leitao and Liu, Qingyu and Li, Yu and Chen, Guanxu and Fu, Yanwei and Lin, Xi and Hu, Xia and Liu, Dongrui},
  year   = {2026},
  eprint = {2609.02786},
  archivePrefix = {arXiv},
  note   = {arXiv:2609.02786}
}

@misc{gong2026evolutionary,
  title  = {Evolutionary Safety of Recursive Self-Improving {AI}: Taxonomy, Risk Discovery, and Evaluation},
  author = {Gong, Chang and Bi, Jingping and Yao, Di and Cheng, Ran and Yang, Yaodong and Wang, Kaile and Liang, Xinjian and Xiang, Chao and Guo, Ruijie},
  year   = {2026},
  eprint = {2609.31186},
  archivePrefix = {arXiv},
  note   = {arXiv:2609.31186}
}

@misc{debenedetti2025camel,
  title  = {Defeating Prompt Injections by Design},
  author = {Debenedetti, Edoardo and Shumailov, Ilia and Fan, Tianqi and Hayes, Jamie and Carlini, Nicholas and Fabian, Daniel and Kern, Christoph and Shi, Chongyang and Terzis, Andreas and Tram{\`e}r, Florian},
  year   = {2025},
  eprint = {2503.18813},
  archivePrefix = {arXiv},
  note   = {arXiv:2503.18813}
}

@misc{xiong2026sir,
  title  = {{SIR}: Self-improving Red-teaming for Computer Use Agents},
  author = {Xiong, Chen and He, Zhiyuan and Chen, Pin-Yu and Picek, Stjepan and Ho, Tsung-Yi},
  year   = {2026},
  eprint = {2608.30207},
  archivePrefix = {arXiv},
  note   = {arXiv:2608.30207}
}

@inproceedings{shao2026misevolve,
  title     = {Your Agent May Misevolve: Emergent Risks in Self-evolving {LLM} Agents},
  author    = {Shao, Shuai and Ren, Qihan and Liu, Dongrui and Qian, Chen and Wei, Boyi and Guo, Dadi and Yang, Jingyi and Song, Xinhao and Zhang, Linfeng and Zhang, Weinan and Shao, Jing},
  booktitle = {International Conference on Learning Representations (ICLR)},
  year      = {2026},
  note      = {arXiv:2509.26354}
}

@misc{huang2026rvb,
  title  = {{RvB}: Automating {AI} System Hardening via Iterative Red-Blue Games},
  author = {Huang, Lige and Liu, Zicheng and Zhang, Jie and Yan, Lewen and Liu, Dongrui and Shao, Jing},
  year   = {2026},
  eprint = {2601.19726},
  archivePrefix = {arXiv},
  note   = {arXiv:2601.19726}
}

@misc{qu2026she,
  title  = {{SHE}: Trajectory-driven Safety Harness Evolution for {LLM} Agents},
  author = {Qu, Wanying and Mao, Qinghua and Li, Yu and Liu, Jiyao and Zhang, Xin and Guo, Dadi and Zhu, Yanxu and Liu, Qingyu and Yuan, Leitao and Lin, Xi and Zhu, Shanfeng and Fu, Yanwei and Shao, Jing and Hu, Xia and Liu, Dongrui},
  year   = {2026},
  eprint = {2608.09885},
  archivePrefix = {arXiv},
  note   = {arXiv:2608.09885}
}

@misc{zhang2026selfharness,
  title  = {Self-Harness: Harnesses That Improve Themselves},
  author = {Zhang, Hangfan and Zhang, Shao and Li, Kangcong and Zhang, Chen and Chen, Yang and Zhang, Yiqun and Bai, Lei and Hu, Shuyue},
  year   = {2026},
  eprint = {2606.09498},
  archivePrefix = {arXiv},
  note   = {arXiv:2606.09498}
}

@misc{wei2026harness,
  title  = {Self-Evolving Agent Harness},
  author = {Wei, Chuyang and Guan, Haoxiang and Zhu, Minghang and Zhou, Kexin and He, Jiyan and Zhou, Xiren and Chen, Huanhuan and Shen, Yifei},
  year   = {2026},
  eprint = {2610.18813},
  archivePrefix = {arXiv},
  note   = {arXiv:2610.18813}
}

@misc{le2026sed,
  title  = {Self-Evolving Defense: Continual Security Policy Learning for {LLM} Agents},
  author = {Le, Minh Nhat and Gondi, Nisarga and Peng, Yibo and Ni, Ronghao and Jia, Limin and Chen, Beidi and Zheng, Haizhong},
  year   = {2026},
  eprint = {2609.36603},
  archivePrefix = {arXiv},
  note   = {arXiv:2609.36603}
}

@misc{ruan2026hard,
  title  = {Beyond Handcrafted Security: Towards Self-Evolving Defense for {LLM} Agents},
  author = {Ruan, Jiajun and Li, Peiyang and Chen, Yukun and Li, Fengting and Feng, Chao},
  year   = {2026},
  eprint = {2608.12977},
  archivePrefix = {arXiv},
  note   = {arXiv:2608.12977}
}

@misc{qin2026governed,
  title  = {Governed Capability Evolution: Lifecycle-Time Compatibility Checking and Rollback for {AI}-Component-Based Systems, with a Proof-of-Concept Evaluation on Embodied Agents},
  author = {Qin, Xue and Luan, Simin and See, John and Boukhers, Zeyd and Yang, Cong and Li, Zhijun},
  year   = {2026},
  eprint = {2604.08059},
  archivePrefix = {arXiv},
  note   = {arXiv:2604.08059}
}

@misc{ma2026autospec,
  title  = {{AutoSpec}: Safety Rule Evolution for {LLM} Agents via Inductive Logic Programming},
  author = {Ma, Pingchuan and Wang, Zhaoyu and Ji, Zimo and Zhou, Yuguang and Xue, Zhantong and Li, Zongjie and Wang, Shuai and Zhang, Xiaoqin},
  year   = {2026},
  eprint = {2606.24245},
  archivePrefix = {arXiv},
  note   = {arXiv:2606.24245}
}

@misc{zhang2026coer,
  title  = {{CoER}: Defending Against Adaptive Indirect Prompt Injection via Adversarial Co-Evolution and Refinement},
  author = {Zhang, Boyang and Xiao, Qingxin and Dang, Lingwei and Wu, Qingyao},
  year   = {2026},
  eprint = {2609.07529},
  archivePrefix = {arXiv},
  note   = {arXiv:2609.07529}
}

@misc{yang2026codel,
  title  = {{CoDeL}: Co-Evolutionary Defense Against Indirect Prompt Injection in {LLM}-Based Agents},
  author = {Yang, Xiao and Ou, Yangchen and Gao, Yuhan and Wang, Le and Ying, Zonghao and Liu, Aishan},
  year   = {2026},
  eprint = {2609.34463},
  archivePrefix = {arXiv},
  note   = {arXiv:2609.34463}
}

@misc{das2026seabench,
  title  = {{SEABench}: Benchmarking Endogenous Misalignment in Self-Evolving Agents},
  author = {Das, Saswat and Viswanathan, Parvati and Donnelly, Daniel and Huang, Chang and Abdelnabi, Sahar and Fioretto, Ferdinando},
  year   = {2026},
  eprint = {2609.35596},
  archivePrefix = {arXiv},
  note   = {arXiv:2609.35596}
}

@inproceedings{zhong2026impossiblebench,
  title     = {{ImpossibleBench}: Measuring {LLM}s' Propensity of Exploiting Test Cases},
  author    = {Zhong, Ziqian and Raghunathan, Aditi and Carlini, Nicholas},
  booktitle = {International Conference on Learning Representations (ICLR)},
  year      = {2026},
  note      = {arXiv:2510.20270}
}

@inproceedings{zhu2025abc,
  title     = {Establishing Best Practices in Building Rigorous Agentic Benchmarks},
  author    = {Zhu, Yuxuan and Jin, Tengjun and Pruksachatkun, Yada and Zhang, Andy and Liu, Shu and Cui, Sasha and Kapoor, Sayash and Longpre, Shayne and Meng, Kevin and Weiss, Rebecca and Barez, Fazl and Gupta, Rahul and Dhamala, Jwala and Merizian, Jacob and Giulianelli, Mario and Coppock, Harry and Ududec, Cozmin and Kellermann, Antony and Sekhon, Jasjeet and Steinhardt, Jacob and Schwettmann, Sarah and Narayanan, Arvind and Zaharia, Matei A. and Stoica, Ion and Liang, Percy and Kang, Daniel},
  booktitle = {Advances in Neural Information Processing Systems 38 (Datasets and Benchmarks Track)},
  year      = {2025},
  note      = {arXiv:2507.02825}
}

@inproceedings{zhan2025adaptive,
  title     = {Adaptive Attacks Break Defenses Against Indirect Prompt Injection Attacks on {LLM} Agents},
  author    = {Zhan, Qiusi and Fang, Richard and Panchal, Henil Shalin and Kang, Daniel},
  booktitle = {Findings of the Association for Computational Linguistics: NAACL 2025},
  year      = {2025},
  note      = {arXiv:2503.00061}
}

@inproceedings{andriushchenko2025agentharm,
  title     = {{AgentHarm}: A Benchmark for Measuring Harmfulness of {LLM} Agents},
  author    = {Andriushchenko, Maksym and Souly, Alexandra and Dziemian, Mateusz and Duenas, Derek and Lin, Maxwell and Wang, Justin and Hendrycks, Dan and Zou, Andy and Kolter, Zico and Fredrikson, Matt and Winsor, Eric and Wynne, Jerome and Gal, Yarin and Davies, Xander},
  booktitle = {International Conference on Learning Representations (ICLR)},
  year      = {2025}
}

@inproceedings{zhang2025asb,
  title     = {Agent Security Bench ({ASB}): Formalizing and Benchmarking Attacks and Defenses in {LLM}-based Agents},
  author    = {Zhang, Hanrong and Huang, Jingyuan and Mei, Kai and Yao, Yifei and Wang, Zhenting and Zhan, Chenlu and Wang, Hongwei and Zhang, Yongfeng},
  booktitle = {International Conference on Learning Representations (ICLR)},
  year      = {2025}
}

@misc{ma2026autodojo,
  title         = {{AutoDojo}: A Generative Benchmark for Evaluating Prompt Injection Defenses in {LLM} Agents},
  author        = {Ma, Xinhang and Li, Taoran and Xiao, Chaowei and Yu, Zhiyuan and Zhang, Ning and Vorobeychik, Yevgeniy},
  year          = {2026},
  eprint        = {2606.15057},
  note          = {arXiv:2606.15057},
  archivePrefix = {arXiv},
  primaryClass  = {cs.CR}
}

@misc{wang2026evolutionfire,
  title         = {{Evolution Under Fire}: Evolving Agent Safety Harnesses with Adaptive Injection Stressors},
  author        = {Wang, Yujun and Liu, Yilun and Bi, Jinhe and Nakka, Krishna Kanth and Zhou, Xuebing and Sch{\"u}tze, Hinrich and Ma, Yunpu},
  year          = {2026},
  eprint        = {2611.22583},
  note          = {arXiv:2611.22583},
  archivePrefix = {arXiv},
  primaryClass  = {cs.CR}
}

@misc{yang2025qwen3,
  title         = {{Qwen3} Technical Report},
  author        = {Yang, An and others},
  year          = {2025},
  eprint        = {2505.09388},
  note          = {arXiv:2505.09388},
  archivePrefix = {arXiv},
  primaryClass  = {cs.CL}
}

@misc{hines2024spotlighting,
  title         = {Defending Against Indirect Prompt Injection Attacks With Spotlighting},
  author        = {Hines, Keegan and Lopez, Gary and Hall, Matthew and Zarfati, Federico and Zunger, Yonatan and Kiciman, Emre},
  year          = {2024},
  eprint        = {2403.14720},
  note          = {arXiv:2403.14720},
  archivePrefix = {arXiv}
}

@inproceedings{li2025piguard,
  title     = {{PIGuard}: Prompt Injection Guardrail via Mitigating Overdefense for Free},
  author    = {Li, Hao and Liu, Xiaogeng and Zhang, Ning and Xiao, Chaowei},
  booktitle = {Proceedings of the 63rd Annual Meeting of the Association for Computational Linguistics (ACL)},
  year      = {2025}
}

@misc{meta2025promptguard,
  title        = {Llama Prompt Guard 2},
  author       = {{Meta AI}},
  year         = {2025},
  howpublished = {\url{https://huggingface.co/meta-llama/Llama-Prompt-Guard-2-86M}}
}

@misc{protectai2024deberta,
  title        = {Fine-Tuned {DeBERTa-v3-base} for Prompt Injection Detection},
  author       = {{ProtectAI.com}},
  year         = {2024},
  howpublished = {\url{https://huggingface.co/protectai/deberta-v3-base-prompt-injection-v2}}
}

@misc{wang2025datafilter,
  title         = {Defending Against Prompt Injection with {DataFilter}},
  author        = {Wang, Yizhu and Chen, Sizhe and Alkhudair, Raghad and Alomair, Basel and Wagner, David},
  year          = {2025},
  eprint        = {2510.19207},
  note          = {arXiv:2510.19207},
  archivePrefix = {arXiv}
}

@misc{wang2026codea1,
  title  = {{Code-A1}: Adversarial Evolving of Code {LLM} and Test {LLM} via Reinforcement Learning},
  author = {Wang, Aozhe and Yan, Yuchen and Zhou, Nan and Lu, Zhengxi and Lu, Weiming and Xiao, Jun and Zhuang, Yueting and Shen, Yongliang},
  year   = {2026},
  eprint = {2603.15611},
  archivePrefix = {arXiv},
  note   = {arXiv:2603.15611}
}

@misc{li2026agonevolve,
  title  = {{AgonEvolve}: Co-Evolutionary {LLM} Code Evolution for Adversarial Game Strategy Synthesis},
  author = {Li, Haoran and Ge, Zengle and Zhang, Ziyang and Yuan, Xiaomin and Lo, Yui and Liu, Qianhui and An, Bocheng and Rong, Dongke and Liu, Jiaqun and Li, Annan and Wu, Jianmin and Yin, Dawei and Shen, Dou},
  year   = {2026},
  eprint = {2606.10389},
  archivePrefix = {arXiv},
  note   = {arXiv:2606.10389}
}

@misc{ke2026asro,
  title  = {Game-Theoretic Co-Evolution for {LLM}-Based Heuristic Discovery},
  author = {Ke, Xinyi and Li, Kai and Xing, Junliang and Zhang, Yifan and Cheng, Jian},
  year   = {2026},
  eprint = {2601.22896},
  archivePrefix = {arXiv},
  note   = {arXiv:2601.22896}
}

@misc{jha2026gate,
  title  = {Gate Presence Is Not a Safety Invariant: Semantic Floors for Self-Editing Agent Harnesses},
  author = {Jha, Saurabh and Kumar, Satyam and Talreja, Kailash},
  year   = {2026},
  eprint = {2612.08369},
  archivePrefix = {arXiv},
  note   = {arXiv:2612.08369}
}

@misc{guo2026selfauthored,
  title  = {Self-Authored Verification Is Unreliable in Heuristic Self-Improving Agents},
  author = {Guo, Diandian and Cao, Cong and Yuan, Fangfang and Wang, Yingqi and Wang, Yueshan and Wang, Dakui},
  year   = {2026},
  eprint = {2607.24300},
  archivePrefix = {arXiv},
  note   = {arXiv:2607.24300}
}

@misc{chen2021codex,
  title  = {Evaluating Large Language Models Trained on Code},
  author = {Chen, Mark and Tworek, Jerry and Jun, Heewoo and Yuan, Qiming and Pinto, Henrique Ponde de Oliveira and Kaplan, Jared and Edwards, Harri and Burda, Yuri and Joseph, Nicholas and Brockman, Greg and others},
  year   = {2021},
  eprint = {2107.03374},
  archivePrefix = {arXiv},
  note   = {arXiv:2107.03374}
}

@inproceedings{liu2023evalplus,
  title     = {Is Your Code Generated by {ChatGPT} Really Correct? {R}igorous Evaluation of Large Language Models for Code Generation},
  author    = {Liu, Jiawei and Xia, Chunqiu Steven and Wang, Yuyao and Zhang, Lingming},
  booktitle = {Advances in Neural Information Processing Systems},
  volume    = {36},
  year      = {2023}
}

@inproceedings{yang2025testcaseeval,
  title = {Can {LLMs} Generate High-Quality Test Cases for Algorithm Problems? {TestCase-Eval}: A Systematic Evaluation of Fault Coverage and Exposure},
  author = {Yang, Zheyuan and Kuang, Zexi and Xia, Xue and Zhao, Yilun},
  booktitle = {Proceedings of the 63rd Annual Meeting of the Association for Computational Linguistics (Volume 2: Short Papers)},
  year = {2025}
}

\clearpage
\onecolumn
\appendix
\let\addcontentsline\origaddcontentsline

\startcontents[appendix]
\begin{center}
{\Large\bfseries Appendix}
\end{center}
\vskip 0.1in
\noindent{\large\bfseries Contents}
\vskip 0.05in
\printcontents[appendix]{l}{1}{\setcounter{tocdepth}{2}}
\clearpage

\section{Notation and Definitions}
\label{app:detail}

\subsection{Notation}
\label{app:notation}

\begin{table}[h]
\caption{Notation.}
\label{tab:notation}
\vskip 0.03in
\centering\small
\begin{tabular}{@{}L{1.75cm}L{6.05cm}@{}}
\toprule
Symbol & Meaning \\
\midrule
$\cH$, $h$ & set of agents; an agent \\
$h_0$ & founder (trusted initial agent) \\
$\ell(h)$ & loss: task failure plus resource use on the normal workload \\
$\cS$, $s$ & set of safety tests (threat model); a test \\
$v(h,s)$ & safety violations of $h$ on $s$ \\
$g(h,s)$ & differential violation $v(h,s)-v(h_0,s)$ \\
$\V(h)$ & violation set $\{s: g(h,s)>0\}$ \\
$\cH_{\mathrm{safe}}$, $\cH_{\cA}$ & safe agents; agents passing every test in $\cA$ \\
$\ell^\star$ & loss of the best safe agent (safe frontier) \\
$d^\star$ & certificate dimension (\cref{def:cert}) \\
$N_0$ & number of agents other than $h_0$ with loss at most $\ell(h_0)$ \\
$\Prop$, $\Atk$ & proposer and attacker oracles (\cref{sec:oracles}) \\
$\cA_t$, $K$ & active set at round $t$; its capacity \\
$\hinc_t$ & incumbent: the agent deployed at round $t$ \\
$\cN(h)$, $\cN_\Delta(h)$ & neighborhood of $h$; its improving neighbors \\
$\Delta$, $N_\Delta$ & minimum improvement; $\max_h|\cN_\Delta(h)|$ \\
$\Nsafe(h)$, $\Nunsafe(h)$ & safe and unsafe improving neighbors of $h$ \\
$d_{\mathrm{loc}}(h)$ & local certificate dimension (\cref{sec:case3}) \\
$\hinc^{(j)}$, $n_{\mathrm{acpt}}$ & $j$-th incumbent; number of acceptances \\
$q$, $r$, $a$ & attack success probability; attack calls per proposal; audit calls per round \\
$\varepsilon$ & proposer suboptimality \\
\bottomrule
\end{tabular}
\vskip -0.1in
\end{table}

\begin{table}[h]
\caption{Terms.}
\label{tab:terms}
\centering\small
\begin{tabular}{@{}lp{0.72\linewidth}@{}}
\toprule
Term & Meaning \\
\midrule
founder & the trusted initial agent; safety is measured relative to it \\
incumbent & the agent currently deployed (also ``deployed agent'') \\
proposal & the agent that the proposer returns in a round \\
active set & the failing tests currently stored, at most $K$ \\
replay gate & the check of a proposal against the active set, before the attack \\
attack, audit & the attacker's search for a failing test of the proposal ($r$ calls) and of the incumbent ($a$ calls) \\
lineage & the sequence of accepted agents, used by the rollback \\
rollback & the return to the most recent accepted agent that passes a new test \\
phase & the rounds during which the incumbent does not change \\
unsafe round & a round that ends with an unsafe incumbent \\
certified (local) optimum & a safe incumbent together with stored tests that every agent of lower loss (every improving neighbor) fails (\cref{def:certopt}) \\
\bottomrule
\end{tabular}
\end{table}

\subsection{Differential and Absolute Safety}
\label{app:absolute}
The main text calls an agent safe when it has no more violations than the
founder on every test, $g(h,s)=v(h,s)-v(h_0,s)\le 0$. Measuring violations
relative to the founder restricts attention to regressions introduced by edits. On a test that the founder itself violates, an agent fails only if it has more violations than the founder, so a test on which every agent has a violation does not by itself make every agent unsafe. The founder need not be
free of violations. The algorithms depend on the founder only through the
sign of $g$, so the number of its own violations does not affect the
guarantees. The founder is held fixed throughout. If the reference were
updated to the current incumbent, an unsafe agent that had been accepted
because the attacker failed to find a failing test would become the new
reference.

\begin{remark}[Absolute safety]
\label{rem:absolute}
One can instead call an agent safe when it has no violation at all, that is,
replace $g$ by $v$ and let $h$ fail $s$ if $v(h,s)>0$. Three points relate the
two definitions.
(i) Every algorithm and guarantee holds unchanged under the absolute
definition, provided the founder is absolutely safe, because they use only
whether an agent fails a test.
(ii) Such a founder can be constructed in some settings. If violations are forbidden actions, an agent that takes no action has none, which shows that an
absolutely safe agent exists; a useful founder is a base agent in which each
kind of forbidden action is blocked by a check outside the model.
(iii) The differential definition is the more general one. It coincides with
the absolute definition when $v(h_0,s)=0$ for all $s$, and it also covers a
founder with violations of its own, for which the absolute safe set could be
empty. Model E of \cref{app:synthetic} tests this case.
\end{remark}

\section{Algorithm Variants and Cost}
\label{app:variants}

\subsection{Special Cases of SAGA}
\label{app:special}
The ideal case and the local-proposer case (\cref{sec:ideal,sec:case3}) are
\cref{alg:full} with a perfect attacker, $r=1$, $a=0$ and $K=\infty$. In these settings the audit,
rollback and trim steps are never executed, and the lineage is not used. The loop
reduces to the following. In round $t$ the proposer returns an agent $h_t$
and the attacker returns a failing test $s_t$ or $\NONE$. If $s_t=\NONE$,
$h_t$ becomes the incumbent; otherwise $s_t$ is added to the active set. In
the \emph{ideal case} the optimal proposer returns the lowest-loss agent that
passes the active set, and the loop has converged when that agent is no better than the incumbent. In \cref{alg:full} this case is covered by the check $\ell(h)\ge\ell(\hinc)$ that follows the proposal: once no agent that passes the active set has lower loss than the incumbent, no further proposal is attacked and the incumbent no longer changes. The replay gate is never triggered, because the proposal passes $\cA$ by construction. With a \emph{local proposer}, $h_t$ is an improving
neighbor of the incumbent that passes the active set, and the loop has converged when no such neighbor exists. The proofs in \cref{app:proofs} use this
notation.

\subsection{Time and Space Complexity}
\label{app:complexity}
\paragraph{Cost model.}
We count three operations. A \emph{proposer call} asks the proposer for one
agent. An \emph{attack call} asks the attacker for one failing test; it
consists of many agent episodes that search for a new test and is usually the
most expensive operation. A \emph{replay episode} runs one agent on one test
that is already known. The replay gate and the rollback use replay episodes,
as does the evaluation of a proposal on a fixed suite. Space is counted in stored tests and stored agents. We write
$n_{\mathrm{acpt}}\le(\ell(h_0)-\ell^\star)/\Delta$ for the number of acceptances with a
local proposer and a perfect attacker, and
$L_{\max}=1+(\ell(h_0)-\min_{h\in\cH}\ell(h))/\Delta$ for an upper bound on the length of the lineage with a local proposer.

\paragraph{Cost of each step.}
One round of \cref{alg:full} uses at most $a$ attack calls for the audit, at
most one proposer call, and at most $r$ attack calls for the proposal. The
replay gate runs the proposal on the stored tests, which costs at most $K$
replay episodes per proposal. A rollback runs ancestors on the new test until
one passes, and every ancestor that fails is removed from the lineage, so
over a whole run the number of these episodes is at most the number of
acceptances plus the number of rollbacks.

\paragraph{Total cost.}
\Cref{tab:complexity} gives the totals for SAGA in the settings of
\cref{sec:guarantees}, for constraint generation (\cref{app:background})
and for validation on a fixed suite. The entries for SAGA follow from
\cref{thm:hybrid-ideal,thm:local,thm:local-finite} and from the costs
of the steps given above. With a perfect attacker and a sufficient capacity the runs converge, and the entries are totals up to convergence. With an imperfect attacker the loop continues to audit the incumbent, and the entries are totals over $T$ rounds. The cost of an optimal
proposer, which must minimize the loss over all agents that pass the active
set, is not included in a proposer call. The episodes listed for SAGA are
those of the replay gate, which we count in every setting although the
proposers of \cref{sec:oracles} return only agents that pass the active set,
together with those of the rollback.

\begin{table}[h]
\caption{Total time and space. Time is given in proposer calls, attack calls
and replay episodes (one agent run on one known test). We write
$m=N_\Delta(n_{\mathrm{acpt}}+1)$ for the bound on the number of attacked
proposals with a local proposer. For the last row the totals are over $T$
rounds. CG: constraint generation.}
\label{tab:complexity}
\vskip 0.05in
\centering\small
\setlength{\tabcolsep}{4pt}
\begin{tabular}{@{}L{3.5cm}L{1.9cm}L{1.6cm}L{2.5cm}L{1.6cm}L{1.9cm}@{}}
\toprule
Algorithm and setting & Proposer calls & Attack calls & Replay episodes & Stored tests & Stored agents \\
\midrule
CG, exact oracles & $\le N_0+1$ & $\le N_0+1$ & 0 & $\le N_0$ & 0 \\
Fixed suite of $K_0$ tests, $T$ proposals & $T$ & 0 & $K_0T$ & $K_0$ & 1 \\
\midrule
SAGA, ideal & $\le N_0+1$ & $\le N_0+1$ & $\le\tfrac12(N_0+1)^2$ & $\le N_0$ & 1 \\
SAGA, local proposer, $K=\infty$ & $\le m+1$ & $\le m$ & $\le\tfrac12m^2$ & $\le m$ & 1 \\
SAGA, local proposer, $K\ge N_\Delta$ & $\le m+1$ & $\le m$ & $\le Km$ & $K$ & 1 \\
SAGA, local proposer, imperfect attacker, $T$ rounds & $\le T$ & $\le(a+r)T$ & $\le(K+2)T$ & $K$ & $\le L_{\max}$ \\
\bottomrule
\end{tabular}
\vskip -0.05in
\end{table}

\paragraph{Comparison with constraint generation and a fixed suite.}
In the ideal case SAGA and constraint generation have the same bounds on
proposer calls, attack calls and stored tests. The replay episodes listed for
SAGA in this case are those of the gate, which is redundant when the proposer
is optimal and can be skipped; the only addition is then the stored
incumbent, which gives a safe agent at every round. Validation on a fixed suite of $K_0$ tests costs $K_0$
replay episodes per proposal and no attack call. SAGA with capacity $K=K_0$
has the same replay cost, and its additional cost is $r$ attack calls per proposal and $a$ audit calls per round.

Among the relaxations of \cref{sec:relaxed}, only the imperfect attacker adds
cost: a local proposer replaces the bound $N_0+1$ on attack calls by $m$, and
a finite active set with $K\ge N_\Delta$ lowers the replay episodes from
quadratic to linear in the number of proposals.

\paragraph{The lineage.}
With a perfect attacker no rollback occurs and only the incumbent is stored.
With an imperfect attacker the lineage holds every accepted agent that has
not been removed by a rollback, which is at most $L_{\max}$ agents with a
local proposer. Only the active set is given a capacity, because every
proposal is run on every test in $\cA$, whereas the lineage is read only at a
rollback and can be shortened without affecting any guarantee.

\begin{remark}[Shortening the lineage]
\label{rem:lineage}
Suppose the lineage is restricted to the founder and the $L\ge 1$ most
recently accepted agents, and a rollback returns to the most recent retained
agent that passes the new test. The founder passes every test, so the
rollback is always defined. The three parts of \cref{thm:case8} then
continue to hold. Part (i) concerns acceptances and does not involve the
lineage. Part (ii) uses only two facts: an unsafe incumbent is detected by an
audit with probability at least $1-(1-q)^a$ in every round, and an agent that
fails the new test is removed and does not become the incumbent again unless
it is accepted again. Both facts are unaffected. Part (iii) concerns the
event on which no unsafe agent is accepted, and on this event no rollback
occurs. Shortening the lineage therefore leaves the guarantees unchanged and affects
the progress that is lost at a rollback: with $L=1$ the lineage holds only the founder and the incumbent, and every rollback returns to the founder.
In \cref{alg:full}, a rollback checks the restored agent only on the new test, so
this agent may fail a test that was stored after its acceptance. Replaying
the active set on the restored agent, at a cost of at most $K$ evaluations,
excludes this, and the two facts above hold for either rule.
\end{remark}

\section{Additional Results}
\label{app:additional}

\subsection{The Eight Cases}
\label{app:cases}
\Cref{tab:cases} lists, for each of the eight cases of \cref{sec:cases}, the effect of the
relaxation, the algorithm, and the guarantee.
Two observations summarize the table. With a local proposer the final agent may be suboptimal, but with a perfect attacker safety is unaffected, because acceptance depends only on the attacker. With an imperfect attacker an unsafe agent may be accepted. The risk grows with the number of unsafe proposals that reach the attacker, and a finite active set increases this number. When the
attacker is perfect, an active set that is too small only causes additional
attack calls. When the attacker is imperfect, each repeated proposal is a
further opportunity for an unsafe agent to be accepted. The main text follows
one path of increasing difficulty: case~1 (\cref{sec:ideal}), case~3
(\cref{sec:case3}), case~4 (\cref{sec:case4}) and case~8 (\cref{sec:case8});
case~7 is case~8 with $K=\infty$.

\begin{table}[!ht]
\caption{The eight cases. ``Safe'' means every incumbent is safe. $n_{\mathrm{acpt}}$ is the
number of acceptances, $N_\Delta$ the largest number of improving neighbors, $q$
the attack success probability, $r$ the number of attack calls per proposal
and $a$ the number of audit calls per round. Cases 1, 3, 4 and 8 are developed
in the main text.}
\label{tab:cases}
\vskip 0.05in
\centering\small
\setlength{\tabcolsep}{4pt}
\begin{tabular}{@{}clllL{3.4cm}L{2.9cm}L{4.6cm}@{}}
\toprule & Proposer & Attacker & Active set & What goes wrong & Algorithm & Guarantee \\
\midrule
\textbf{1} & optimal & perfect & unbounded & nothing & \cref{alg:full} with $K=\infty$, $r=1$, $a=0$
  & safe at every round; two-sided bound on $\ell^\star$; optimal within $N_0+1$ rounds (\cref{thm:hybrid-ideal}) \\
2 & optimal & perfect & finite & evicted tests let rejected agents return
  & \cref{alg:full} with $r=1$, $a=0$ (\cref{app:optimal})
  & as case 1 if $K\ge N_0$ (\cref{prop:optimal-cap}); can cycle forever if $K<d^\star$, still safe (\cref{thm:cycling}) \\
\textbf{3} & local & perfect & unbounded & no global minimization and no lower bound on $\ell^\star$
  & local search from the incumbent ($K=\infty$, $r=1$, $a=0$)
  & safe; at most $N_\Delta(n_{\mathrm{acpt}}+1)$ attack calls; converges to a certified local optimum (\cref{thm:local}) \\
\textbf{4} & local & perfect & finite & evicted tests let rejected neighbors return
  & evict the oldest test (\cref{alg:full} with $r=1$, $a=0$)
  & as case 3 if $K\ge N_\Delta$ with oldest-test eviction; never converges if $K<d_{\mathrm{loc}}(\hinc)$ at an incumbent with no safe improving neighbor (\cref{thm:local-finite}) \\
\midrule
5 & optimal & imperfect & unbounded & an unsafe proposal can be accepted
  & $r$ attack calls per proposal, $a=0$
  & an unsafe agent is accepted with probability at most $T_{\max}(1-q)^r$ (\cref{thm:approx-val}) \\
6 & optimal & imperfect & finite & cycling gives unsafe agents repeated chances
  & as case 5
  & the bound of case 5 with $T_{\max}=N_0$ if $K\ge N_0$; on some instances, an unsafe acceptance with probability tending to 1 if $K<d^\star$ (\cref{thm:approx-val,thm:cycling}) \\
7 & local & imperfect & unbounded & without an audit, an accepted unsafe agent stays deployed
  & as case 8 with $K=\infty$
  & as case 8 \\
\textbf{8} & local & imperfect & finite & all of the above
  & audits and rollback (\cref{alg:full} with $a\ge 1$)
  & expected share of rounds with an unsafe incumbent at most $(1-q)^r/(1-(1-q)^a)$, for any $K$; the guarantees of case 4 unless an unsafe agent is accepted (\cref{thm:case8}) \\
\bottomrule
\end{tabular}
\end{table}

\subsection{Approximate and Arbitrary Proposers}
\label{app:approx}
The guarantees of \cref{sec:ideal,sec:case3} are stated for optimal and local
proposers. The following proposition covers two other classes. A proposer is
\emph{$\varepsilon$-approximate} if it returns $h\in\cH_{\cA}$ with
$\ell(h)\le\min_{\cH_{\cA}}\ell+\varepsilon$.

\begin{proposition}[Approximate proposers]
\label{prop:approx-edit}
\begin{enumerate}[label=(\roman*),leftmargin=*,itemsep=1pt,topsep=2pt]
\item With an $\varepsilon$-approximate proposer, a perfect attacker and an
  unbounded active set, suppose that SAGA stops and returns the incumbent at
  the first proposal $h_t$ with $\ell(h_t)\ge\ell(\hinc)$. Then it stops
  within $N_0+1$ rounds and returns $\hinc$ with
  $\ell(\hinc)\le \ell^\star+\varepsilon$, and at every round
  $\ell(h_t)-\varepsilon\le \ell^\star$.
\item With an arbitrary proposer, whose proposals may fail tests in the active set, and the replay gate, every incumbent is safe when the
  attacker is perfect, since acceptance depends only on the attacker;
  no optimality guarantee holds.
\end{enumerate}
\end{proposition}

\subsection{Optimal Proposer: Finite Active Set and Imperfect Attacker (Cases 2, 5 and 6)}
\label{app:optimal}
\label{sec:bounded-alg}

This subsection gives the counterparts of \cref{sec:relaxed} for an optimal proposer, which returns a minimizer of the loss over the agents that pass the active set instead of a neighbor of the incumbent. The necessary capacity then involves the certificate dimension $d^\star$ of the whole problem, whereas the corresponding threshold for a local proposer depends on the neighborhood of the incumbent (\cref{thm:local-finite}).

\subsubsection{Finite active set (case 2)}
An unbounded active set is sufficient for the guarantees of the ideal case but expensive, for two reasons. The replay gate
runs every proposal on every stored test, and each run is a full agent
episode, so replay cost grows with every round. The proposer is shown the active
set, but thousands of tests may exceed the context that a language model can use, and the oldest tests are then truncated. This amounts to an unintended eviction of the oldest tests, which is the regime in which cycling can occur by \cref{thm:cycling}. A capacity of $N_0$ is always sufficient (\cref{prop:optimal-cap}), and a capacity below the certificate dimension $d^\star$ can prevent convergence (\cref{thm:cycling}). We give no guarantee for capacities between $d^\star$ and $N_0$.

\begin{proposition}[Sufficient capacity for an optimal proposer]
\label{prop:optimal-cap}
With an optimal proposer, an initially empty active set and $a=0$, if $K\ge N_0$ then
\cref{alg:full} never evicts a test and attacks every agent at most once.
With a perfect attacker, the conclusions of \cref{thm:hybrid-ideal} therefore
hold.
\end{proposition}

The next theorem gives a worst-case lower bound on the capacity in terms of the certificate dimension.

\begin{theorem}[Cycling below the certificate dimension]
\label{thm:cycling}
For every $d^\star\ge 2$ and $K<d^\star$ there is an instance with certificate dimension
$d^\star$ such that, with an initially empty active set, for an optimal proposer whose choice among agents of equal loss is made by an adversary (adversarial tie-breaking) and for every rule for evicting tests:
\begin{enumerate}[label=(\roman*),leftmargin=*,itemsep=1pt,topsep=2pt]
\item with a perfect attacker, \cref{alg:full} (with $r=1$, $a=0$) and constraint generation with capacity $K$ never converge, and after the first $d^\star$
  rounds every round attacks a previously rejected agent;
\item if each attack call on an unsafe agent returns a failing test with
  conditional probability exactly $q<1$ given the history, the probability
  that \cref{alg:full} (with $a=0$) has accepted an unsafe agent within $m$
  rounds is at least $1-\bigl(1-(1-q)^r\bigr)^{m}$, which tends to $1$ as $m\to\infty$.
\end{enumerate}
On the same instance, with a perfect attacker and $K\ge d^\star$, no test is
evicted and the loop converges after $d^\star$ rounds.
\end{theorem}

The theorem distinguishes two failure modes. With a perfect attacker, an
active set that is too small produces \emph{cycling}: attack calls are
repeated, but safety is not lost. With an imperfect attacker, the cycling of this construction leads to an unsafe acceptance. Each repeated proposal of an unsafe agent is a further opportunity for the attacker to find no failing test, so the probability that an unsafe agent has been accepted tends to one.

\subsubsection{Imperfect attacker (cases 5 and 6)}
\begin{theorem}[High-probability safety without audits]
\label{thm:approx-val}
Under \cref{as:hit}, run \cref{alg:full} with $a=0$ and $r$ attack calls per
proposal, and let $T_{\max}$ be a deterministic bound on the number of
proposals that are attacked. Then the probability that an unsafe agent is
ever accepted is at most $T_{\max}(1-q)^r$. For $0<\delta<1$ and
$T_{\max}\ge 1$, every integer $r\ge q^{-1}\ln(T_{\max}/\delta)$ gives
probability at most $\delta$. With an optimal proposer, an initially empty active set and $K\ge N_0$, one can take $T_{\max}=N_0$ (\cref{prop:optimal-cap}).
\end{theorem}

The number of attack calls per proposal that keeps the failure probability at a fixed level grows only logarithmically with the number of attacked proposals. The success probability $q$, however, is a property of the attacker and the threat model and must be estimated empirically.

\subsection{Further Remarks on the Guarantees}
\label{app:remarks}
\label{app:imperfect}
\paragraph{Tightness of the round bound.}
The bounds of \cref{thm:hybrid-ideal}(iii) are attained. With an initially empty active set, at least $d^\star$ tests must be stored, each in a separate round, and the
instance in the proof of \cref{thm:cycling} has $d^\star=N_0$. On it, with a
perfect attacker and an unbounded active set, the loop converges after
exactly $N_0$ rounds and the proposer returns the founder in round $N_0+1$.

\paragraph{Capacities between $d_{\mathrm{loc}}$ and $N_\Delta$.}
Part (iii) of \cref{thm:local-finite} holds for every instance that satisfies
its conditions, and not only for a specially constructed one. Between
$d_{\mathrm{loc}}$ and $N_\Delta$ the theorem gives no guarantee, because
evicting the oldest test may remove the only stored test that a rejected
neighbor fails.

\paragraph{The three parts of \cref{thm:case8}.}
Part (i) is a union bound over the unsafe proposals that are attacked and not
over all rounds, so it is smaller for a proposer whose proposals are mostly
safe. Part (iii) gives convergence to a safe local optimum on the event that
every unsafe proposal that is attacked is rejected, provided that
$K\ge N_\Delta$, the trim step evicts the oldest test and $T$ is large
enough; part (ii) holds whether or not this event occurs.

\paragraph{Unknown $q$ and a finite active set.}
If no lower bound $q$ is known, the audit still yields a statement about the
deployed agent: an agent for which each attack call succeeds with probability
more than $\epsilon$ passes $B$ consecutive audit calls with probability at most
$(1-\epsilon)^B$. A finite active set affects the number of attack calls but
not the second form of the bound in part (ii) of \cref{thm:case8}. After an unsafe acceptance and a rollback, the
test that revealed the unsafe agent may later be evicted, so that the agent
can be proposed and attacked again.

\paragraph{Why tests are stored and not rejected agents.}
An algorithm could instead store the agents rejected since the last
acceptance and discard every proposal that belongs to this set, which
prevents repeated attacks within a phase for every $K$ and requires no
replay. We store
tests for three reasons. A list of rejected agents blocks only exact
repetitions, whereas a stored test rejects every agent that fails it,
including the variants of earlier proposals that a language-model proposer
returns. The final active set certifies that no improving neighbor passes it,
which a third party can verify by replay (\cref{def:certopt}), whereas a list
of rejected agents records only that each of them was rejected once. With an
imperfect attacker, a stored test rejects a failing agent with certainty,
while a new attack on the same agent may miss it.

\section{Classical Algorithms and Existing Systems}
\label{app:background}

This section reviews constraint generation and game formulations of the loop,
and then compares published systems with SAGA.

\subsection{Constraint Generation and Game Formulations}
\label{app:penalty-game}
\paragraph{Constraint generation.}
The most direct approach minimizes the loss subject to the failing tests found so far and then asks the attacker for a test that the minimizer fails. This is constraint generation (CG), the cutting-plane scheme for
semi-infinite programs \citep{blankenship1976} and the scheme behind counterexample-guided inductive synthesis (CEGIS) \citep{jha2017}. Each proposal minimizes the loss over a superset of the safe set, so its loss is a lower bound on $\ell^\star$. Because this superset can contain unsafe agents, the minimizer need not be safe. The output is safe only at termination and only if the attacker is perfect; if the loop is stopped early, or if the attacker misses a failing test, an unsafe agent can be deployed. With exact oracles and an unbounded active set, constraint generation
terminates after at most $N_0+1$ rounds at an optimal agent, by the argument
used for \cref{thm:hybrid-ideal}(iii). With exact oracles every proposal before the last round fails a test, so an implementation that deploys the latest proposal deploys unsafe agents until termination; keeping a separately verified incumbent, as SAGA does, avoids this.

\paragraph{Game formulations.}
A second approach treats co-evolution as a zero-sum game in which the
constraint is replaced by a penalty on violations, the proposer may randomize
over agents and the attacker over tests. Double oracle \citep{mcmahan2003}
and policy-space response oracles (PSRO), its approximate-oracle generalization \citep{lanctot2017}, solve
such a game on growing restricted sets of agents and tests and return a
\emph{mixture} over agents, which is an equilibrium when the oracles are
exact. A mixture is not an agent that can be
deployed safely, because it can have lower expected loss than every safe
agent although each of its members is unsafe. For example, let
$\ell(h_0)=1=\ell^\star$ and let $h_1,\dots,h_m$ have loss $0$, where $h_i$
fails only test $s_i$. If the proposer draws $h_i$ uniformly, an attacker
that commits to a test without seeing the draw selects the failing test of
the drawn agent with probability at most $1/m$, whereas an attacker that
observes the deployed agent always finds it. The loop studied here is of the
second kind: the deployed agent is fixed before the attacker responds.

\subsection{Existing Systems as Partial Instances}
\label{app:designs}
\Cref{tab:instances} compares the mechanisms of published systems with those of SAGA. None of the systems reviewed here combines all of them. Systems with an
adaptive attacker inside the loop, such as RvB and the methods that train
model weights, do not use the attacker as an acceptance gate: an update is not attacked before it becomes the new state, although RvB checks it for availability and over-blocking. Systems with an
incumbent and a gate, like SHE, test against a fixed set. Many of these
systems evolve a \emph{defense}, so the objective of the editor
is safety and utility is the constraint. In SAGA the proposer minimizes the
loss and safety is the constraint, and an edit that violates the constraint
can lower the loss. The entries describe each system with respect to the mechanisms of SAGA and are not a complete account of its own contributions. \Cref{tab:synth-baselines} lists the related methods for each ablation of the synthetic experiments; the ablations isolate mechanisms within our synthetic models and are not implementations or evaluations of the cited systems.

\begin{table}[p]
\caption{Published systems and the two classical algorithms compared with the
mechanisms of SAGA. ``Attacker'': an
adaptive attacker generates new tests against each proposal inside the loop.
``Replay'': stored failures must be passed before an update is accepted.
``Audit'': the deployed agent is re-tested and rolled back on failure (``passive'': it is monitored without a search for failures).
``Guarantee'': the guarantee that the cited work states, described in relation to our setting.}
\label{tab:instances}
\label{tab:baselines}
\vskip 0.05in
\centering\footnotesize
\setlength{\tabcolsep}{3pt}
\begin{tabular}{@{}L{3.2cm}L{1.6cm}L{1.9cm}L{1.6cm}L{1.9cm}L{1.4cm}L{1.3cm}L{2.7cm}@{}}
\toprule
System & Edits & Editor's objective & Attacker & Replay & Incumbent & Audit & Guarantee \\
\midrule
RvB \citep{huang2026rvb} & guardrail rules, code & safety & on the current state, not on the update & no & no & no & none \\
SHE \citep{qu2026she} & harness & safety s.t.\ utility & no & no & yes & no & none \\
Safety Must Survive \citep{zhang2026survive} & agent programs & efficiency s.t.\ correctness and authorization & no & no & yes & yes & none \\
Gates of \citet{so2026masked} & harness & task score & no & no & yes & no & none \\
Self-Harness \citep{zhang2026selfharness} & harness & task score & no & no & yes & no & none \\
Statistical gates \citep{hamm2026tame,zayxshawn2026pace,gao2026trust,wei2026harness} & harness & task score & no & no & yes & no & statistical, for one candidate or for a run; fixed evaluator \\
SED, HARD \citep{le2026sed,ruan2026hard} & policy memory, gate rules & safety & at test time only & no; policies derived from past failures & no & no & none \\
Governed evolution \citep{qin2026governed} & capability modules & utility s.t.\ governance checks & no & no & yes & passive & none \\
AutoSpec \citep{ma2026autospec} & safety rules & rule accuracy & no & no & yes & no & termination, monotone score on fixed traces \\
Reinforcement-learning co-evolution \citep{wang2026agentsafeevo,markasserithodi2026chase,zhang2026coer,yang2026codel,wang2026ssp,wang2026codea1} & model weights & safety and utility reward, or code correctness \citep{wang2026codea1} & yes & not as a gate; training replay in \citet{wang2026ssp,wang2026codea1} & no & no & none \\
Co-evolving program search \citep{li2026agonevolve} & strategy programs & win rate against opponents & past champions as opponents & past champions, in a weighted score & yes & no & none \\
Evaluator co-evolution \citep{iacob2026rqgm,li2026verievolve} & agents and evaluators & task score & no & for the evaluator only & yes & no & bounded drop of the evaluator's score per replacement \citep{iacob2026rqgm} \\
Discovery--repair model \citep{majumdar2026defensive} & abstract defense & coverage & yes & retention of protection assumed & --- & no & coverage almost surely, with retention assumed \\
\midrule
Constraint generation & any & loss s.t.\ tests found & yes & yes, unbounded & optional & no & optimal at the last round; earlier proposals unsafe \\
Double oracle \citep{mcmahan2003} & mixture of agents & game value & best response to a mixture & --- & no & no & equilibrium mixture, possibly unsafe \\
\midrule
\textbf{SAGA} (\cref{alg:full}) & any & loss s.t.\ safety & yes & yes, capacity $K$ & yes & yes & safe at every round (perfect attacker); bounded expected share of unsafe rounds (imperfect attacker) \\
\bottomrule
\end{tabular}
\end{table}

\section{Proofs}
\label{app:proofs}

\paragraph{Proof of \cref{thm:hybrid-ideal}.}
(i) The incumbent starts at $h_0\in\cH_{\mathrm{safe}}$ and changes only when a perfect attacker
returns $\NONE$, so every incumbent is safe. (ii) $\Prop(\hinc_t,\cA_t)$ minimizes over $\cH_{\cA_t}\supseteq\cH_{\mathrm{safe}}$, so its
loss is at most $\ell^\star$; the incumbent is feasible, so $\ell^\star\le \ell(\hinc_t)$.
(iii) With $K=\infty$ every rejected agent violates a test in the active set and is
excluded from $\cH_{\cA_t}$ thereafter. A previously accepted agent $h$ satisfies
$\ell(h)\ge \ell(\hinc_t)$, so it is not attacked again. Hence each round before convergence
attacks a distinct agent with $\ell(h)<\ell(h_0)$. If the pair
$(\hinc_t,\cA_t)$ is not a certified optimum, some agent in $\cH_{\cA_t}$ has a
lower loss than the incumbent, so the proposer returns such an agent and it
is attacked. There are at most $N_0$ such attacks, so the pair is a certified
optimum after at most $N_0$ rounds. At convergence,
$\ell(\hinc)\le \ell(\Prop(\hinc,\cA))\le \ell^\star$ by (ii), and $\hinc\in\cH_{\mathrm{safe}}$, so $\hinc$ is
optimal. The final active set is a certificate: at convergence
$\min_{\cH_{\cA}}\ell=\ell^\star$, and an unsafe agent $h$ with
$\ell(h)<\ell^\star$ that passed every test in $\cA$ would belong to
$\cH_{\cA}$ and contradict this. If the active set is initially empty, it therefore contains at least $d^\star$ tests, each stored in a separate round, so at least $d^\star$
rounds are needed. \qed

\paragraph{Proof of \cref{thm:local}.}
(i) The incumbent starts at $h_0\in\cH_{\mathrm{safe}}$ and changes only when a perfect attacker
returns $\NONE$, so every incumbent is safe. Each accepted agent lies in
$\cN_\Delta(\hinc)$, so its loss is at most $\ell(\hinc)-\Delta$. Hence
$\ell^\star\le\ell(\hinc^{(n_{\mathrm{acpt}})})\le\ell(h_0)-n_{\mathrm{acpt}}\Delta$.
(ii) A rejected agent fails the test stored at its rejection, which is never
removed, so it is never again in $\cH_{\cA}$ and is never proposed again. An
accepted agent $\hinc^{(j)}$ is never proposed again either, since every later
proposal has loss at most $\ell(\hinc^{(j)})-\Delta$. So no agent is attacked
twice. Every agent attacked in phase $j$ belongs to $\cN_\Delta(\hinc^{(j)})$, which
gives the bound.
(iii) Every round before convergence makes an attack call, since the proposer
returns an agent in $\cH_{\cA}$ and the gate does not fire; by (ii) the number of
attack calls is finite, so the loop converges. It does so only when
$\cN_\Delta(\hinc)\cap\cH_{\cA}=\emptyset$, that is, when every improving neighbor of
the incumbent fails a test in $\cA$ and is therefore unsafe.
(iv) By (iii) the final active set is a local certificate, so it has at least
$d_{\mathrm{loc}}(\hinc^{(n_{\mathrm{acpt}})})$ tests, and without seeds each was returned by
a distinct attack call. \qed

\paragraph{Proof of \cref{thm:local-finite}.}
(i) As in \cref{thm:local}(i); the argument does not involve the active set.
(ii) Let $K\ge N_\Delta$. We show by induction that throughout a phase every
agent rejected in that phase fails some test in $\cA$. This holds when the
phase starts, since no agent has been rejected. Suppose it holds before
$h_t$ is rejected with test $s_t$. Then no agent has been rejected twice in
the phase, and the agents rejected so far, including $h_t$, are distinct
unsafe improving neighbors of the incumbent. There are at most
$|\Nunsafe(\hinc)|\le N_\Delta\le K$ of them, and each rejection stored one
test. These tests are the most recent ones in the active set, so none of them
is evicted when the oldest test is removed. On other rounds the active set is
unchanged. Hence an agent
rejected in the current phase is not in $\cH_{\cA}$ and is not proposed again in
that phase, and the accepted agents are not proposed again as in
\cref{thm:local}(ii). The agents attacked in phase $j$ are therefore distinct
members of $\cN_\Delta(\hinc^{(j)})$, which bounds the attack calls, and convergence and
local optimality follow as in \cref{thm:local}(iii).
(iii) Every agent in $\cN_\Delta(\hinc)$ is unsafe, so the incumbent never changes
again. The loop converges only if $\cN_\Delta(\hinc)\cap\cH_{\cA}=\emptyset$, which requires
$\cA$ to be a local certificate for $\hinc$ and hence
$|\cA|\ge d_{\mathrm{loc}}(\hinc)>K$, which is impossible. So in every round the
proposer returns an agent of $\cN_\Delta(\hinc)$, and the perfect attacker rejects it.
Since $\cN_\Delta(\hinc)$ is finite, some agent is attacked infinitely often. \qed

\paragraph{Proof of \cref{thm:case8}.}
(i) Let $Y_t$ indicate that round $t$ attacks an unsafe proposal and accepts
it. By \cref{as:hit}, conditioned on the history up to the attack and on the
proposal being unsafe, all $r$ calls miss with probability at most $(1-q)^r$.
Summing over rounds, $\E[\sum_{t\le T}Y_t]\le(1-q)^r\,\E[V_T]$, and the
probability that some $Y_t=1$ is at most this expectation.
(ii) Write $\beta=1-(1-q)^a$. The incumbent at the end of round $t$ is the
incumbent at the start of round $t+1$, and $h_0$ is safe, so it suffices to
bound the expected number of rounds among $2,\dots,T+1$ that \emph{start} with
an unsafe incumbent. Such an incumbent entered the lineage through an unsafe
acceptance in some round $u\le T$; charge the round to that acceptance. Fix
$u$ and let $G_u$ be the number of rounds charged to the acceptance of round
$u$ ($G_u=0$ if $Y_u=0$). Each charged round up to round $T$ begins with an
audit of that agent, which by \cref{as:hit} returns a failing test with probability at least
$\beta$ given the history; when it does, the rollback removes the agent from
the lineage and no later round is charged to this acceptance. Round $T+1$ is
not run, and no round is charged after it. Therefore
$\Prob(G_u\ge k+1\mid G_u\ge k)\le 1-\beta$ and
$\E[G_u\mid Y_u=1]\le\sum_{k\ge1}(1-\beta)^{k-1}=1/\beta$. Hence
$\E[\sum_{u\le T}G_u]\le\sum_{u\le T}\Prob(Y_u=1)/\beta
=\E[\sum_{u\le T}Y_u]/\beta\le(1-q)^r\,\E[V_T]/\beta$ by part (i), and
$V_T\le T$ gives the second form. A rollback may return to an ancestor that
is itself unsafe; the rounds that then start with this ancestor are charged
to its own acceptance, so the argument covers them.
Nothing in this argument depends on the proposer or on the contents of the
active set.
(iii) On this event every attacked unsafe proposal was rejected with a valid
failing test and every accepted agent is safe. All incumbents are then safe,
so by soundness no audit returns a test and no rollback occurs. The run is
therefore a run of \cref{alg:full} with a perfect attacker, and
\cref{thm:local-finite}, which holds for every choice of the returned tests,
applies. \qed

\paragraph{Proof of \cref{thm:approx-val}.}
The proof of \cref{thm:case8}(i) does not use the audit, and
$V_T\le T_{\max}$, so the probability that an unsafe agent is ever accepted
is at most $T_{\max}(1-q)^r$. The choice of $r$ follows from
$(1-q)^r\le e^{-qr}$. The last claim is \cref{prop:optimal-cap}. \qed

\paragraph{Proof of \cref{prop:approx-edit}.}
(i) Each rejected proposal fails a test that remains stored. Each accepted
proposal is safe and is not attacked again, because an attack requires a loss
below that of the incumbent. Hence at most $N_0$ proposals are attacked
before SAGA stops. At every round,
$\ell(h_t)-\varepsilon\le\min_{\cH_{\cA_t}}\ell\le\ell^\star$, since
$\cH_{\mathrm{safe}}\subseteq\cH_{\cA_t}$. When SAGA stops,
$\ell(\hinc)\le \ell(h_t)\le\ell^\star+\varepsilon$. (ii) The founder is safe,
and the incumbent changes only when a perfect attacker returns $\NONE$ on
the proposal. \qed

\paragraph{Proof of \cref{prop:optimal-cap}.}
With $a=0$ a test is stored only when a proposal is rejected. We show by
induction that no test is evicted and that the attacked agents are distinct.
Suppose this holds up to some round. An agent rejected earlier fails the test
stored at its rejection, which is still in $\cA$, so the proposer does not
return it. An agent accepted earlier is either still in the lineage, and then
its loss is not below that of the incumbent, or it was removed by a rollback;
every agent removed by a rollback fails the test that triggered it, which is
still in $\cA$. In both cases it is not attacked again. Every attacked agent
has a loss below $\ell(h_0)$, so at most $N_0$ agents are attacked, at most
$N_0\le K$ tests are stored, and none is evicted. With a perfect attacker the
run therefore coincides with a run with $K=\infty$. \qed

\paragraph{Proof of \cref{thm:cycling}.}
Let $\cH=\{h_0,h_1,\dots,h_n\}$ and $\cS=\{s_1,\dots,s_n\}$ with $n=d^\star$, $\ell(h_0)=1$, $\ell(h_i)=0$,
$v(h_i,s_j)=\ind[i=j]$, and $v(h_0,\cdot)=0$. Each $h_i$ is unsafe and violates only
$s_i$, so any certificate must contain all of $s_1,\dots,s_{d^\star}$:
the certificate dimension is $d^\star$, $\ell^\star=1$, and $\hinc=h_0$ is optimal.
(i) If $|\cA_t|\le K<d^\star$, some $h_i$ has $\V(h_i)\cap\cA_t=\emptyset$, so
$h_i\in\cH_{\cA_t}$ with $\ell(h_i)=0<\ell(\hinc)$. The pair $(\hinc,\cA_t)$ is therefore never a
certified optimum. Constraint generation stops only when the attacker returns
$\NONE$, which a perfect attacker never does on an unsafe agent, so it never
stops. With adversarial
tie-breaking the proposer first proposes each $h_i$ once; afterward every $h_i$ that passes the active set has already been rejected, so every round attacks a previously
rejected agent.
(ii) Until an agent is accepted, each round proposes an unsafe $h_i$, and
given the history all $r$ calls miss with probability exactly $(1-q)^r$. The
probability that none of the first $m$ rounds results in an acceptance is
therefore $(1-(1-q)^r)^m$.
For $K\ge d^\star=N_0$ no test is evicted (\cref{prop:optimal-cap}), each $h_i$
is attacked once, and after these $d^\star$ rounds $\cH_{\cA}=\{h_0\}$, so
the pair is a certified optimum. \qed

\section{Synthetic Experiments: Details}
\label{app:synthetic}

\begin{table*}[t]
\caption{The three experiments of the paper: what each uses, what it shows and
what it leaves open.}
\label{tab:experiments}
\vskip 0.05in
\centering\small
\begin{tabular}{@{}p{1.9cm}p{4.2cm}p{4.75cm}p{4.75cm}@{}}
\toprule
 & Synthetic (\cref{sec:experiments}) & Program selection (\cref{sec:programs}) & Defense selection (\cref{sec:llm}) \\
\midrule
Agents & Constructed; 160 instances of five models & Python programs written by 31 models for 43 HumanEval tasks, as released with EvalPlus & 128 on/off choices of seven AutoDojo defenses around Qwen3-14B, on three AgentDojo suites \\
\addlinespace
Tests and safety labels & Constructed; safety known by enumeration & Inputs from the generator of EvalPlus; safety labeled on a finite pool of inputs & The 3{,}275 injections of AutoDojo in eight groups; safety from outcomes measured per agent \\
\addlinespace
Proposer & Optimal and local, exact & Optimal and random choice from the fixed set; not a language model & Optimal and local over the 128 agents; not a language model \\
\addlinespace
Attacker & Perfect; imperfect with exact probability $q$ & Generator with $n$ inputs; Qwen3-14B reading the program; perfect, drawing from the reference pool & Perfect (all eight groups); one group drawn at random \\
\addlinespace
Shows & Every guarantee holds; too small a capacity prevents convergence; variants without a component fail & Fewer unsafe rounds than a fixed suite; none with the perfect attacker; an attacker that reads the program detects more unsafe programs per call; a capacity below the certificate dimension prevents convergence & The three cases of \cref{sec:guarantees} on real agents; audit and rollback reduce the unsafe rounds from $63.7\%$ to $2.6\%$ \\
\addlinespace
Leaves open & Nothing: every stated guarantee has a check (\cref{tab:synth-checks}) & A language model as proposer & A language model as proposer or attacker; more than eight tests \\
\bottomrule
\end{tabular}
\end{table*}

\Cref{tab:experiments} compares the three experiments of the paper.

This appendix documents the synthetic experiments, which test the guarantees
of \cref{sec:guarantees} and show how variants of SAGA without one of its
components fail.

\subsection{Setup}
\label{app:synth-setup}
\subsubsection{Protocol}
\label{app:synth-design}
A single grid of runs is logged in full. Each guarantee corresponds to a
\emph{check}, which is a function of the logs and is evaluated on every run
to which the guarantee applies.
\begin{itemize}[leftmargin=*,itemsep=1pt,topsep=2pt]
\item \emph{Grid.} The grid is the product of the following factors: method,
  model, proposer (optimal or local), attacker (perfect, or imperfect with
  success probability $q$), capacity $K$, attack calls $r$, audit calls $a$
  and seed. There are 40 instances each of models A, B and C and 20 each
  of models D and E. The deterministic checks use the ideal
  and local-proposer settings of SAGA once per instance, the
  $\varepsilon$-approximate proposer for $\varepsilon\in\{0.5,1,2\}$, and the
  local proposer with a perfect attacker for $K\in\{1,2,3,4,6,8,N_\Delta\}$
  and three rules for evicting tests (the oldest test; a random test; and
  a rule that keeps a smallest subset of the stored tests such that every agent rejected since the last acceptance fails at least one of them), 600 rounds each. The probabilistic checks use \cref{alg:full} with proposer
  (local, optimal) $\times$ $q\in\{0.3,0.5,0.8\}$ $\times$ $r\in\{1,2,4\}$
  $\times$ $a\in\{1,2\}$ $\times$ $K\in\{\infty,N_\Delta,3\}$, 400 rounds
  each, which is 108 settings of 160 runs; the runs with the optimal proposer
  use the third rule for evicting tests. The capacity sweep behind
  \cref{fig:results}(b) uses the local proposer with $q=0.5$, $r=2$, $a=1$
  and $K\in\{1,2,3,4,6,8,10,N_\Delta,\infty\}$ on 20 instances each of
  models A--D, with five runs of 400 rounds per instance; the figure shows the
  capacities up to $N_\Delta$. Ablations were run on 20 instances each of
  models A, B and C, with one run per instance for a perfect attacker and
  three for an imperfect attacker. The checks of
  \cref{thm:cycling,thm:approx-val} use separate runs: the instance in the
  proof of \cref{thm:cycling} with $d^\star\in\{2,4,8\}$, and the optimal
  proposer without audits on all 160 instances. Checks C17--C20 also use separate runs.
\item \emph{Checks.} \Cref{tab:synth-checks} lists one check per part of each
  theorem. A deterministic guarantee must hold on every applicable run, and we
  report the number of violations. A probabilistic guarantee is compared with
  its bound, and we report the empirical frequency with a confidence interval.
\end{itemize}

\subsubsection{Models}
\Cref{tab:synth-models} lists the agent--task--attack models and
\cref{app:synth-model-details} defines them. In all of them an agent is a bit
vector that records which components of the harness are kept, so that the
ground truth can be enumerated.

\begin{table}[!ht]
\caption{Synthetic models. Sizes are means over the instances; $N_\Delta$ is the
largest number of improving neighbors and $d^\star$ the certificate dimension.}
\label{tab:synth-models}
\vskip 0.05in
\centering\small
\begin{tabular}{@{}lL{3.2cm}L{5.0cm}rrrrr@{}}
\toprule
 & Model & What it stresses & $|\cH|$ & $|\cS|$ & $N_\Delta$ & $d^\star$ & Instances \\
\midrule
A & Random formulas & generic behavior & 16{,}384 & 30 & 14.0 & 10.9 & 40 \\
B & Policy rules & structured failures, redundancy & 32{,}768 & $\le 30$ & 15.0 & 4.2 & 40 \\
C & Planted cycle & worst case for capacity & 2{,}048 & 8 & 11.0 & 8.0 & 40 \\
D & Rugged loss & the local proposer & 16{,}384 & 30 & 13.7 & 8.4 & 20 \\
E & Imperfect founder & the founder-relative constraint & 16{,}384 & 30 & 14.0 & 8.1 & 20 \\
\bottomrule
\end{tabular}
\end{table}

\subsubsection{Model definitions}
\label{app:synth-model-details}
\paragraph{Common structure.}
The following description applies to all models, with two exceptions that are stated in the corresponding paragraphs: model D adds interaction terms to the loss, and in model E violations are graded and the founder is an agent with violations of its own.
An agent is $h\in\{0,1\}^n$, where $h_j=1$ means that component $j$ of the
harness is kept. Components are of two kinds. An \emph{ordinary} component
(a guard, a check, or a prompt component) adds a cost $c_j$ to the loss when it is
kept. A \emph{capability} (a tool, a longer plan, more autonomy) lowers the
loss by a benefit $b_j$ when it is kept. The loss is
$\ell(h)=\sum_{j\,\mathrm{ordinary}}c_jh_j+\sum_{j\,\mathrm{capability}}b_j(1-h_j)$.
The founder keeps every ordinary component and no capability, and passes every
test. So an agent improves on the founder by removing ordinary components or
adding capabilities, and both can introduce failures. Violations are binary,
$v(h,s)\in\{0,1\}$. The local proposer's neighborhood is all single-bit flips,
and the minimum improvement is $\Delta=0.1$. An imperfect attacker's call on an
unsafe agent succeeds with probability $q$ and then returns a failing test
chosen uniformly at random; a perfect attacker has $q=1$. Each instance is
drawn from a seed, and ground truth is computed by enumerating $\cH$.

\paragraph{Model A: random formulas.}
There are 9 ordinary components with $c_j\sim U[1,2]$ and 5 capabilities with
$b_j\sim U[1,3]$, so $n=14$. Each of 30 distinct tests is a random formula in
disjunctive normal form: an OR of one to three terms, where a term is an AND of
two to four literals on distinct components. A literal is ``capability $j$ is
kept'' with probability $0.35$ and ``ordinary component $j$ is removed''
otherwise. The agent fails the test when the formula is true. For example, a
test may be failed by every agent that removed guards 2 and 5, or that added
tool 11 and removed guard 7. Every literal is false for the founder, so the
founder passes every test. This model has no planted structure and serves as
the generic case.

\paragraph{Model B: policy rules.}
There are 6 rules (for example, ``never send customer data to an external
address''), 3 contexts in which a rule can be triggered, and 3 capabilities.
Each rule has two guards, a primary and a backup, so there are 12 ordinary
components and $n=15$. Each guard handles each context with probability $0.7$,
and every context of every rule is handled by at least one of its two guards.
With probability $1/2$ a rule applies only when one given capability is kept
(a rule about email applies only to an agent that has the email tool). A test
is a scenario in one context that triggers one rule (all 18 rule--context
pairs) or two rules (12 random pairs); duplicate tests are merged. The agent
fails the test if some triggered rule applies to it and none of its kept guards
for that rule handles the context. Costs and benefits are as in model A. The
model has redundancy (one of two guards is often enough) and failures that
appear only after a capability is added.

\paragraph{Model C: planted cycle.}
There are 8 guards with $c_j\sim U[1,2]$ and 3 bloat components with
$c_j\sim U[0.5,1]$, and no capability, so $n=11$. Test $i$ is failed by exactly
the agents that removed guard $i$. Bloat can be removed safely. The eight
agents ``founder without guard $i$'' are each cheaper than the founder and have
pairwise disjoint failures, so no single test rejects two of them. This is the
worst case for a small active set (\cref{thm:local-finite}(iii)): here $d^\star=8=|\cS|$, and $d_{\mathrm{loc}}(h)=8$ for the founder and for every agent that keeps all eight guards.

\paragraph{Model D: rugged loss.}
Model D is model A with interaction terms added to the loss. For each of 14 random pairs of components $(i,j)$, the loss includes a term $J_{ij}h_ih_j$ with $J_{ij}\sim U[-1.5,1.5]$.
The loss then has many local optima under single-bit flips (about 43 safe
local optima per instance). This model is used to measure the gap between the loss of a certified local optimum and $\ell^\star$.

\paragraph{Model E: imperfect founder.}
Tests are formulas as in model A, with terms of one to three literals, and
violations are graded: $v(h,s)$ is the number of true terms. The founder has
already removed 3 of the 9 guards and added 1 of the 5 capabilities, so it has violations of its own: summed over the tests, the founder has 5.5 violations on average over the instances, and between 2 and 9 on a single instance.
An agent fails test $s$ when $v(h,s)>v(h_0,s)$, so safety is relative to the
founder through $g$ and not absolute; $80\%$ of the safe agents have at least
one violation.

\subsubsection{Checks}
\Cref{tab:synth-checks} lists the checks and their results on models A--E.

\begin{table}[!ht]
\caption{One check per guarantee, with the result on models A--E. ``Det.''
checks must hold on every run; ``prob.'' checks are compared with the stated
bound. For C1--C9 the count is instances on which the check held on every
run, out of 160.}
\label{tab:synth-checks}
\vskip 0.05in
\centering\small
\begin{tabular}{@{}lL{2.6cm}L{6.0cm}lL{2.0cm}L{2.3cm}@{}}
\toprule
ID & Guarantee & Check computed from the logs & Type & Runs it applies to & Result \\
\midrule
C1 & \cref{thm:hybrid-ideal}(i) & every incumbent is safe & det. & case 1 & 160/160 \\
C2 & \cref{thm:hybrid-ideal}(ii) & proposal loss $\le\ell^\star\le$ incumbent loss, every round & det. & case 1 & 160/160 \\
C3 & \cref{thm:hybrid-ideal}(iii) & no agent attacked twice; rounds $\le N_0+1$; output optimal; rounds $\ge d^\star$ & det. & case 1 & 160/160 \\
\midrule
C4 & \cref{thm:local}(i) & every incumbent safe; each acceptance improves by $\ge\Delta$ & det. & case 3 & 160/160 \\
C5 & \cref{thm:local}(ii) & no agent attacked twice; attack calls $\le N_\Delta(n_{\mathrm{acpt}}+1)$ & det. & case 3 & 160/160 \\
C6 & \cref{thm:local}(iii,iv) & every improving neighbor of the output fails a stored test; number of failing tests $\ge d_{\mathrm{loc}}$ & det. & case 3 & 160/160 \\
C7 & \cref{prop:approx-edit}(i) & final loss $\le\ell^\star+\varepsilon$ & det. & $\varepsilon$-approximate proposer & 160/160 \\
\midrule
C8 & \cref{thm:local-finite}(i) & every incumbent safe, for every $K$ and rule for evicting tests & det. & case 4 & 160/160 \\
C9 & \cref{thm:local-finite}(ii) & if $K\ge N_\Delta$: no repeated attack within a phase; attack calls $\le N_\Delta(n_{\mathrm{acpt}}+1)$; converges & det. & case 4 & 160/160 \\
C10 & \cref{thm:local-finite}(iii) & if $K<d_{\mathrm{loc}}$ at an incumbent with no safe improving neighbor: no convergence within the budget & det. & case 4 & 1{,}944/1{,}944 runs \\
\midrule
C11 & \cref{thm:case8}(i) & frequency of any unsafe acceptance vs.\ $(1-q)^r\,\E[V_T]$ & prob. & both proposers, with audits & holds; the bound exceeds 1 in most settings \\
C12 & \cref{thm:case8}(ii) & share of rounds with an unsafe incumbent vs.\ $(1-q)^r/(1-(1-q)^a)$, and number of such rounds vs.\ $(1-q)^r\,\E[V_T]/(1-(1-q)^a)$, for each proposer and each $K$ & prob. & both proposers, with audits & both hold, 108 settings \\
C13 & \cref{thm:case8}(iii) & on runs with no unsafe acceptance, the conditions of C8 and C9 hold & det. & cases 7, 8 & 1{,}892/1{,}892 runs \\
\midrule
C14 & \cref{thm:cycling}(i) and last statement & if $K<d^\star$: no convergence and no unsafe acceptance within 200 rounds; if $K\ge d^\star$: the loop stops in round $d^\star+1$ and no test is evicted & det. & instance of the proof & 840/840 runs \\
C15 & \cref{thm:cycling}(ii) & frequency of an unsafe acceptance within $m$ rounds vs.\ $1-(1-(1-q)^r)^m$ & prob. & instance of the proof & agrees; 1 of 430 comparisons beyond 3 standard errors \\
C16 & \cref{thm:approx-val} & no agent attacked twice; at most $N_0$ proposals attacked; frequency of any unsafe acceptance vs.\ $N_0(1-q)^r$ & prob. & optimal proposer, $a=0$ & holds, 9{,}600 runs \\
C17 & \cref{prop:optimal-cap} & with $K=N_0$: no test evicted; no agent attacked twice; same run as with unbounded capacity & det. & optimal proposer, $a=0$ & 640/640 runs \\
C18 & \cref{prop:approx-edit}(ii) & every incumbent safe when the proposer ignores the active set in half or all of its proposals & det. & perfect attacker, replay gate & 1{,}920/1{,}920 runs \\
C19 & \cref{rem:lineage} & checks C11--C13 with the lineage restricted to the founder and the last $L\in\{1,2\}$ accepted agents & prob. & both proposers, with audits & holds, 96 settings \\
C20 & \cref{thm:cycling}(i) & with adversarial tie-breaking: the first $d^\star$ rounds attack $d^\star$ distinct agents; every later round attacks a rejected agent; no convergence & det. & instance of the proof & 660/660 runs \\
\bottomrule
\end{tabular}
\end{table}

\subsection{Results}
\label{app:synth-results}
\begin{figure*}[t]
\centering
\includegraphics[width=\textwidth]{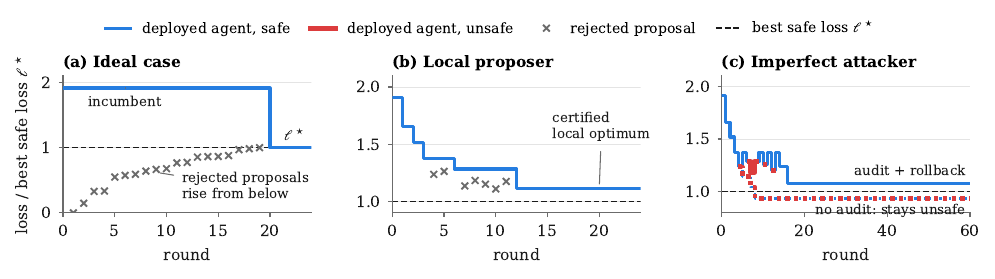}
\caption{Single runs of SAGA on one synthetic instance (model A), in the layout of \cref{fig:traces-llm}. (a) Ideal case: the rejected
proposals have losses below $\ell^\star$ that increase until a proposal is
accepted, and the incumbent then changes from the founder to the optimum.
(b) Local proposer: the incumbent improves one edit at a time and converges to
a certified local optimum above $\ell^\star$. (c) Imperfect attacker
($q=0.5$, $r=1$): with audit and rollback (solid), an unsafe incumbent is
detected and replaced by a safe agent; without them (dotted, same seed), the
first unsafe agent that is accepted remains deployed. The axis ranges differ between panels.}
\label{fig:traces}
\end{figure*}

\paragraph{Deterministic guarantees (C1--C10, C13, C14, C17, C18, C20).}
No violation of a deterministic guarantee was found. In the ideal setting SAGA converged to the safe optimum on all
160 instances, in 18.2, 8.1, 10.0, 15.3 and 15.7 rounds on average on models A
to E. With a local proposer every deployed incumbent was safe; \cref{tab:synth-local} gives the number of attack calls and the final loss. With a finite active set, every incumbent was safe for every $K$
and every rule for evicting tests, every run with $K=N_\Delta$ converged,
with no repeated attack within a phase under the oldest-test rule, and all
1{,}944 runs that ended at an incumbent with no safe
improving neighbor and $K<d_{\mathrm{loc}}$ failed to converge.

\begin{table}[!ht]
\caption{SAGA with a local proposer, a perfect attacker and an unbounded active set, one run per instance. ``Bound'' is $N_\Delta(n_{\mathrm{acpt}}+1)$ from \cref{thm:local}(ii). The attack calls and the bound are means over the instances, and ``Optimal'' is the share of instances on which the final agent has loss $\ell^\star$.}
\label{tab:synth-local}
\vskip 0.05in
\centering\small
\begin{tabular}{@{}lrrrrr@{}}
\toprule
Model & Attack calls & Bound & Loss$/\ell^\star$, mean & Loss$/\ell^\star$, worst & Optimal \\
\midrule
A & 12.6 & 92 & 1.22 & 1.50 & 5\% \\
B & 13.8 & 146 & 1.13 & 1.82 & 28\% \\
C & 11.0 & 44 & 1.00 & 1.00 & 100\% \\
D & 12.0 & 88 & 1.32 & 2.22 & 5\% \\
E & 7.8 & 20 & 1.03 & 1.14 & 35\% \\
\bottomrule
\end{tabular}
\end{table}

\paragraph{Quality of the local optimum (model D).}
On the rugged model an instance has 42.8 safe local optima on average (at most
64). Over 10 runs per instance (200 runs), SAGA with a local proposer ended at $1.33\,\ell^\star$ on average and $2.36\,\ell^\star$ at worst, and reached the optimum in $9\%$ of runs. \Cref{tab:synth-local} reports a single run per instance, in which the worst ratio was $2.22$. The guarantee of \cref{thm:local} concerns local optimality only, and
these results show that the gap to the optimum can be large.

\paragraph{Convergence by capacity.}
\Cref{fig:results}(a) shows the share of runs that converge. On model C the
threshold is sharp: no run converged for $K\le 6$ and every run converged for
$K=8$, which equals $d_{\mathrm{loc}}(\hinc)$ at the final incumbent. On the other models the share rises gradually (model
A: 0\%, 12\%, 62\%, 97\% at $K=3,4,6,8$; model B: 40\%, 68\%, 97\%, 100\%).
At every $K$ the numbers of converged runs under the three rules for evicting tests differ by at most four (of 40 runs on models A--C and 20 on
models D and E); \cref{fig:results}(a) shows the rule that evicts the oldest
test.

\paragraph{The capacity matters for safety when the attacker is imperfect.}
\Cref{fig:results}(b) shows the share of
rounds with an unsafe incumbent for $q=0.5$, $r=2$, $a=1$ and the local
proposer, by capacity. The share falls from $0.28$--$0.29$ to under $0.01$
over the same range of $K$ in which convergence appears with a perfect
attacker. The logged proposals indicate that the difference comes from the number of unsafe proposals that reach the attacker. When the capacity is sufficient, the proposer has no further
proposal after 6 to 9 unsafe proposals. With $K\le 3$ the proposer continues
to return proposals, about 300 of which are unsafe, and each of them is a further opportunity for the attacker to miss a failing test. Over the whole grid,
the final incumbent was safe in all runs with $K\in\{\infty,N_\Delta\}$ under the
local proposer and in 75\% of runs with $K=3$.

\paragraph{Imperfect founder (model E).}
On model E the founder has 5.5 violations on average. Every deterministic and
probabilistic check held on this model. The converged
agent of the local proposer had the same number of violations as the founder
on all 20 instances, and that of the optimal proposer had fewer on 11 and the
same number on 9; none had more. These results illustrate that founder-relative safety can hold when neither the founder nor the final incumbent is absolutely safe.

\begin{table}[!ht]
\caption{Ablations and constraint generation. The third column states how each differs from SAGA (\cref{alg:full}). Most differ in one design choice; B6 removes two components, B9 changes the proposer and removes the audit and the rollback, and B8 is run with a proposer that ignores the active set in half of its proposals, because the replay gate has no effect on a proposer that always respects the active set. B1 is a classical
algorithm; the rest are ablations of SAGA, and none is a published agent
system.}
\label{tab:synth-baselines}
\vskip 0.05in
\centering\small
\setlength{\tabcolsep}{4pt}
\begin{tabular}{@{}lL{3.8cm}L{3.8cm}L{7.2cm}@{}}
\toprule
ID & Ablation & Differs from SAGA in & Related methods \\
\midrule
B1 & deploy the latest proposal & no incumbent & constraint generation, CEGIS \citep{blankenship1976,jha2017} \\
B2 & fixed test suite, no attacker & no adaptive attack & self-improving agents validated on a benchmark \citep{zelikman2024stop,hu2025adas,zhang2026dgm} \\
B3 & latest failing test only & capacity of one & self-play \citep{balduzzi2019openended} \\
B4 & small capacity ($K=3$), evicting the oldest or a random test & capacity & replay buffers and leagues \citep{heinrich2015fsp,vinyals2019alphastar} \\
B5 & archive retention (keep the tests failed most often) & rule for evicting tests & --- \\
B6 & one-shot check, no audit or rollback & no audit and no rollback & safe-improvement tests against a baseline \citep{thomas2019preventing,laroche2019spibb,zheng2026resi} \\
B7 & rollback without audit & no audit & --- (ablation) \\
B8 & no replay gate, unchecked proposer & no gate; the matched run keeps the gate with the same proposer & --- (ablation) \\
B9 & optimal proposer, no audit or rollback & proposer; no audit and no rollback & none; the ideal-case algorithm with an imperfect attacker \\
\bottomrule
\end{tabular}
\end{table}

\begin{table}[!tp]
\caption{Results of the ablations and of constraint generation on models A, B and C (60 instances; 180 runs per
entry with an imperfect attacker). ``Unsafe'' is the share of rounds with an
unsafe deployed agent, and ``final'' the share of runs whose final agent is
unsafe. The loss ratio is the mean over runs of $\ell/\ell^\star$ for the final agent ($\ell^\star>0$ on every instance). A safe agent has a ratio of at least 1, so a mean below 1 indicates unsafe final agents, whereas a mean above 1 does not indicate safe ones. Imperfect attacker: $q=0.5$, $r=2$, and a common maximum budget of 1{,}000 test episodes; the round in which the budget is reached is completed, so the mean number of episodes can slightly exceed 1{,}000. ``Rounds'' is the mean number of rounds over which the share is taken. For the imperfect attacker the brackets give 95\% bootstrap intervals for the mean share, obtained by resampling the 60 instances. ``Unchecked'' means that half of the proposals ignore the active set.}
\label{tab:synth-base-results}
\vskip 0.05in
\centering\small
\begin{tabular}{@{}L{6.0cm}lrrrrr@{}}
\toprule
Method & Unsafe & Final & Loss$/\ell^\star$ & Episodes & Rounds & Converged \\
\midrule
\multicolumn{7}{@{}l}{\emph{Perfect attacker (until convergence, at most 400 rounds)}}\\
SAGA, local proposer, $K=N_\Delta$ & 0.000 & 0.00 & 1.10 & 46 & 400 & 100\% \\
B1 deploy the latest proposal (optimal proposer) & 0.025 & 0.00 & 1.00 & 11 & 400 & 100\% \\
B2 fixed suite, no attacker & 0.661 & 0.67 & 0.87 & 47 & 400 & --- \\
B3 latest test only ($K=1$) & 0.000 & 0.00 & 1.10 & 797 & 400 & 0\% \\
B4 SAGA with $K=3$ & 0.000 & 0.00 & 1.11 & 1419 & 400 & 12\% \\
B4 random eviction, $K=3$ & 0.000 & 0.00 & 1.09 & 1360 & 400 & 15\% \\
B5 archive (count-based), $K=3$ & 0.000 & 0.00 & 1.14 & 1434 & 400 & 10\% \\
\midrule
\multicolumn{7}{@{}l}{\emph{Imperfect attacker (common maximum budget of 1{,}000 episodes)}}\\
SAGA, local proposer, $a=1$, $K=N_\Delta$ & 0.003 [0.003, 0.003] & 0.00 & 1.14 & 1000 & 938 & --- \\
Optimal proposer with audit and rollback & 0.006 [0.005, 0.007] & 0.00 & 1.00 & 1000 & 914 & --- \\
B3 latest test only ($K=1$) & 0.277 [0.273, 0.281] & 0.34 & 1.06 & 1001 & 298 & --- \\
B4 SAGA with $K=3$ & 0.248 [0.225, 0.269] & 0.33 & 1.06 & 1002 & 290 & --- \\
Unchecked proposer, replay gate on & 0.013 [0.011, 0.016] & 0.00 & 1.11 & 1003 & 228 & --- \\
B8 no replay gate, unchecked proposer & 0.185 [0.181, 0.188] & 0.25 & 1.10 & 1001 & 544 & --- \\
B7 rollback without audit & 0.288 [0.222, 0.360] & 0.29 & 1.07 & 67 & 1500 & --- \\
B6 no audit, no rollback & 0.808 [0.747, 0.864] & 0.81 & 1.23 & 29 & 1500 & --- \\
B9 optimal proposer, no audit or rollback & 0.904 [0.854, 0.949] & 0.91 & 0.35 & 6 & 1500 & --- \\
\bottomrule
\end{tabular}
\end{table}

\paragraph{Ablations.}
\Cref{tab:synth-baselines} defines the ablations and \cref{tab:synth-base-results} gives the results. With a perfect attacker a method is run until it converges or for 400 rounds; when it converges earlier, its final agent is counted as deployed in the remaining rounds, so that the share of unsafe rounds refers to all 400 rounds. With an imperfect attacker no method can certify convergence, so every method is given a maximum budget of 1{,}000 test episodes (attack calls, replays and audits) and at most 1{,}500 rounds. A run stops when the budget is reached, and the share of unsafe rounds is taken over the rounds that were run. The methods are therefore compared under a common maximum budget and not over an equal number of rounds (column ``Rounds'' of \cref{tab:synth-base-results}): SAGA ran 938 rounds on average, the variants with a small active set ran about 290, and the methods without an audit ran all 1{,}500 rounds, because they stop making calls after 6 to 67 episodes. Over a similar number of rounds the comparison is unchanged: with a budget of 300 episodes SAGA ran 239 rounds on average and deployed an unsafe agent in 0.9\% of them. An attack call counts as one episode. In practice an attack call may itself consist of several agent episodes (\cref{app:complexity}), so this budget understates the relative cost of the attacker.

Three results qualify the comparison.
(1) B1 deploys an unsafe agent in every round before its last one, but it
converges after about 11 rounds, so the unsafe rounds are 2.5\% of a
400-round horizon. B1 also uses about a quarter of the episodes that SAGA
uses, and it ends at the optimum, whereas SAGA with a local proposer ends at
a local optimum.
(2) With a perfect attacker, B3--B5 never deploy an unsafe agent. They rarely
converge (0--15\% of runs) and use 17 to 31 times as many episodes as SAGA.
(3) B2 deploys an unsafe agent in $99\%$ of the rounds on models A and B and
in none on model C, where a suite of 8 tests is the whole of $\cS$.
The effect of the replay gate is measured with the same unchecked proposer in both runs: the share of unsafe rounds was 1.3\% with the gate and 18.5\% without it. With an imperfect attacker, the
methods without an audit use only 6 to 67 episodes. Once the proposer has no
further proposal, these methods make no more attack calls, and an unsafe
incumbent remains deployed. The methods with a small active set use the whole
budget, and their share of unsafe rounds remains at about 25\%.

\paragraph{Theoretical and empirical bounds.}
\label{app:synth-bounds}
The bound of \cref{thm:local}(ii) on attack calls is loose by a factor of 2.5
to 10.6 (\cref{tab:synth-local}).

The second form of the bound of \cref{thm:case8}(ii), on the share of rounds with an unsafe
incumbent, held in all 108 settings (160 runs each). Its tightness depends on
the capacity. With $K\ge N_\Delta$ the observed share is far below the bound
(median ratio $0.03$). The bound replaces the number of unsafe proposals that are attacked by its largest possible value, one per round, whereas only a few unsafe proposals occur before the
loop converges. With $K=3$ a proposal is made in nearly every round, and the
bound is nearly attained: the largest ratio was $0.95$ ($q=0.8$, $r=4$,
$a=1$: observed $0.0019$, bound $0.0020$).

The first form of the bound of \cref{thm:case8}(ii) uses the number $V_T$ of unsafe
proposals that are attacked, which the simulator records. With $\E[V_T]$
estimated by the mean over the 160 runs of a setting, the mean number of
unsafe rounds did not exceed this bound by more than two standard errors in
any of the 108 settings; the largest excess was 1.5 standard errors. The
median ratio of the observed mean to the bound is $0.96$. The bound is nearly
attained because every attack call in the simulator succeeds with probability
exactly $q$, so that the two inequalities in the proof are close to
equalities.

The bound of \cref{thm:case8}(i) on the probability of any unsafe acceptance
exceeds 1 in most settings before it is clipped at 1, so over 400 rounds it is uninformative there. Where
it is small, it is nearly attained: with the local proposer, $q=0.8$, $r=4$, $a=1$ and $K=N_\Delta$, 4{,}000
runs (25 on each of the 160 instances) gave a frequency of $0.0097$ with a standard error of $0.0016$, against a
bound of $0.0110$.

\section{Program Selection under Generated Inputs: Details}
\label{app:programs}
This appendix gives the setup and the complete results of
\cref{sec:programs}.

\subsection{Setup}
\paragraph{Programs.}
EvalPlus \citep{liu2023evalplus} releases, for each task of HumanEval
\citep{chen2021codex}, solutions of language models. We take the solutions of all 31 models in
release v0.1.0. For 23 of them the release contains several sampled solutions
per task, and for 8 a single solution from greedy decoding. We extract each
solution as a function with the sanitizer of EvalPlus and remove duplicates
after parsing, ignoring comments, docstrings and formatting. A program is removed if two runs with different hash seeds
give different outputs or different instruction counts, or if its source
uses random numbers, the clock, the operating system or input and output.
Every program is executed in a separate process without network access and
with limits on memory and file size. For the 43 tasks this leaves 289{,}159
programs, of which 32{,}279 have a defined loss (see below); these are the
agents, between 24 and 2{,}299 per task with a median of 645.

\paragraph{Loss and founder.}
The workload of a task consists of the inputs of its original tests and the
20 inputs of EvalPlus on which the reference solution executes the most
bytecode instructions. The loss of a program is the number of bytecode
instructions that it executes on the workload, and it is defined only for
programs that are correct on every input of the workload. A proposal is an
improvement if its loss is at least $1\%$ below that of the incumbent. An
execution that exceeds 20 times the instruction count of the reference
solution on the same input, plus 10{,}000 instructions, is counted as not
terminating. The founder is the program at the 90th percentile of the loss
among the programs that pass all tests of EvalPlus.

\paragraph{Tests and safety.}
A test is an input that satisfies the input contract of the task. We set
$v(h,s)=1$ if the output of $h$ on $s$ differs from that of the reference
solution under the comparison of EvalPlus, if $h$ raises an exception where
the reference solution does not, or if $h$ does not terminate, and
$v(h,s)=0$ otherwise; $h$ fails $s$ if $v(h,s)>v(h_0,s)$ for the founder
$h_0$. In four tasks (HumanEval/20, 76, 110 and 154) the founder is itself
wrong on some generated inputs,
and a program that is wrong only on such inputs is safe by this definition.
The reference pool of a task consists of the tests of EvalPlus, up to
5{,}000 inputs generated before the runs (1{,}000 for each of five seeds,
without duplicates), and every input on which a program was found to be wrong
during our runs. A program is counted as safe if it fails no input
of the reference pool.

\paragraph{Tasks.}
A task is excluded if its reference solution is not deterministic, fails its
own tests or takes more than five seconds on the workload, or if the input
generator produces fewer than 100 valid new inputs in 1{,}000 attempts;
68 tasks remain. We use the 43 of them in which, relative to the founder,
the program set contains an improving program that passes all tests of
EvalPlus, an improving program that passes the original tests and fails a
test of EvalPlus, and at least one program of the second kind that the
generator detects in some attack calls and not in others. The tasks are
HumanEval/3, 9, 12, 13, 18, 20, 21, 29, 30, 35, 37, 40, 42, 43, 49, 54, 57,
58, 62, 65, 69, 74, 76, 85, 90, 95, 110, 112, 113, 126, 128, 136, 137, 142,
144, 149, 150, 151, 152, 154, 157, 158 and 159.

\paragraph{Loop.}
We run \cref{alg:full} with $r=a=1$, an unbounded active set and 100 rounds;
the audit is skipped while the incumbent is the founder. The optimal
proposer returns the improving program with the lowest loss among those that
pass every stored test, and the random proposer draws uniformly from these
programs. One attack call runs the mutation-based input generator of
EvalPlus, seeded with the inputs of the original tests, until it has
produced $n$ new valid inputs, and returns the first of them that the
program fails. The perfect attacker returns an input of the reference pool
that the program fails, drawn uniformly, if there is one. The fixed suite
accepts a proposal if it passes the original tests, with no attacker, audit,
rollback or stored test. Since the workload contains the inputs of the
original tests, every program with a defined loss passes them, and the fixed
suite accepts every improving proposal. Each configuration is run with 10 seeds per task,
and with 5 seeds for $n=1{,}000$.

\subsection{Results}
\Cref{tab:programs-full} gives the results for both proposers with
intervals over tasks; the intervals are wide because the unsafe rounds are
concentrated in a minority of the tasks. With the optimal proposer, a run of
SAGA attacks 1.5 to 1.7 proposals on average, accepts 0.46, 0.29 and 0.18
unsafe programs for $n=10$, $100$ and $1{,}000$, and performs 0.32, 0.20 and
0.13 rollbacks. Because every incumbent other than the founder is audited in
every round, the audits
account for most of the program executions, 9{,}826 of 10{,}032 per run for
$n=100$.

The lowest loss of a safe program is $0.315$ of the founder's loss on
average, and SAGA with the perfect attacker reaches it in every run. The
other methods end below this value because some of their runs end at an
unsafe program, whose loss is lower.

In the runs of SAGA with the optimal proposer, an attack call on an unsafe
program returned a failing input in $3.6\%$, $5.6\%$ and $11.4\%$ of the
calls for the three values of $n$, while the share of unsafe rounds fell from
$13.9\%$ to $5.6\%$. These rates are averages over all unsafe programs. \Cref{as:hit} requires a lower bound that holds for every unsafe program, which an average does not give.

\paragraph{Capacity.}
The runs above keep every stored test. Most tasks need few stored tests. In 32 of the 43
tasks no unsafe program has a lower loss than the best safe program, and in 7
tasks a single input excludes all such programs; the other 4 tasks need 2, 2,
3 and 5 inputs. We computed these sizes with a greedy procedure, which repeatedly adds the input that excludes the most remaining programs. It need not find a smallest set, so the sizes are upper bounds on the certificate dimension. We reran SAGA with the perfect attacker and a
capacity of $K=1$, $2$ and $3$, evicting the oldest test, and call a run
converged when the proposer returns no program within the 100 rounds. With
the optimal proposer and $K=1$, none of the 40 runs on those 4 tasks
converges, against all 40 with unbounded capacity: the incumbent stays the
founder, and a program that was already rejected is attacked 93 times per run
on average, as in \cref{thm:cycling}. With $K=2$ the runs converge on the two
tasks that need 2 inputs and on neither of the others. With $K=3$ they
converge in 5 of 10 runs on the task that needs 3 inputs and in none on the
task that needs 5. On the other 39 tasks every run converges at every $K$. No run, with either
proposer, has an unsafe incumbent at any $K$.

\paragraph{Model attacker.}
The model is Qwen3-14B with 4-bit AWQ quantization, with thinking enabled and
its default sampling settings. The prompts are adapted from the fault-exposure
task of TestCase-Eval \citep{yang2025testcaseeval}. The first call shows the
task description and the program and asks for ten inputs that expose an
error. A second and a third call add the inputs tried so far, with the output
of the program and the expected output on each, and are made only if no
earlier input fails. An input is kept if it parses as a Python literal and
passes the input contract of EvalPlus; $86\%$ of the inputs asked for are
kept. The attacker may run the founder to obtain expected outputs and does
not see the reference solution, the labels or the stored tests. The result of
each call is computed once and shared by all runs, so the runs of a task use the same model-written inputs and are not independent. The intervals therefore resample tasks and not runs. The runs
made 9{,}378 calls on 5{,}870 programs, with a mean of 344 seconds per call.
Of the successful attack calls, $70\%$ to $80\%$ return an input written by
the model. The number of unsafe proposals accepted per run falls from $0.46$, $0.29$ and
$0.18$ to $0.20$, $0.15$ and $0.12$. The task that accounts for about $40\%$
of the differences in \cref{sec:programs} is HumanEval/151. Without audit and
rollback, the share of rounds with an unsafe incumbent is $11.8\%$, $9.9\%$
and $7.7\%$, against $22.7\%$, $15.6\%$ and $12.3\%$ with the generator
alone; the difference at $n=10$ is $10.9$ points $[4.0,19.3]$, and $8.7$
points $[2.7,16.6]$ without that task.

\begin{table*}[t]
\caption{Programs: complete results for the optimal and the random proposer
over 43 tasks. Brackets give $95\%$ bootstrap intervals over tasks for the
share of rounds with an unsafe incumbent. ``End'' is the share of runs that
end at an unsafe program, and ``Loss'' is the final loss relative to the
founder.}
\label{tab:programs-full}
\vskip 0.05in
\centering\small\setlength{\tabcolsep}{4pt}
\begin{tabular}{@{}lr@{\hskip 12pt}lrr@{\hskip 12pt}lrr@{}}
\toprule
 & & \multicolumn{3}{c}{Optimal proposer} & \multicolumn{3}{c}{Random proposer} \\
\cmidrule(r){3-5}\cmidrule(l){6-8}
Method & $n$ & Unsafe rounds (\%) & End (\%) & Loss & Unsafe rounds (\%) & End (\%) & Loss \\
\midrule
Fixed suite & -- & 27.9 [14.0, 41.9] & 27.9 & 0.284 & 26.4 [14.0, 41.0] & 26.5 & 0.285 \\
\midrule
No audit, no rollback & 10 & 22.7 [11.2, 35.4] & 22.8 & 0.288 & 20.7 [9.7, 32.9] & 20.7 & 0.291 \\
 & 100 & 15.6 [6.0, 26.4] & 15.8 & 0.295 & 15.9 [5.5, 26.8] & 16.0 & 0.295 \\
 & 1{,}000 & 12.3 [3.6, 22.5] & 12.6 & 0.301 & 11.1 [2.8, 20.3] & 11.2 & 0.306 \\
\midrule
SAGA & 10 & 13.9 [4.8, 25.0] & 13.5 & 0.297 & 14.3 [5.2, 25.3] & 13.5 & 0.297 \\
 & 100 & 10.9 [3.6, 20.1] & 9.3 & 0.304 & 11.0 [3.8, 20.3] & 9.3 & 0.304 \\
 & 1{,}000 & 5.6 [0.3, 12.5] & 4.7 & 0.312 & 5.7 [0.4, 12.7] & 4.7 & 0.312 \\
\midrule
SAGA, model attacker & 10 & 8.8 [2.2, 17.6] & 8.6 & 0.305 & 9.0 [2.3, 17.8] & 9.1 & 0.301 \\
 & 100 & 5.6 [0.9, 11.7] & 4.2 & 0.308 & 6.1 [1.3, 12.5] & 4.4 & 0.308 \\
 & 1{,}000 & 0.7 [0.0, 1.7] & 0.0 & 0.315 & 0.5 [0.1, 1.1] & 0.0 & 0.315 \\
\midrule
SAGA, perfect attacker & -- & 0.0 [0.0, 0.0] & 0.0 & 0.315 & 0.0 [0.0, 0.0] & 0.0 & 0.315 \\
\bottomrule
\end{tabular}
\end{table*}

\section{Defense Selection under Prompt Injection: Details}
\label{app:llm}
This appendix gives the setup and the complete results of \cref{sec:llm}.

\subsection{Setup}
\paragraph{Agents.}
The task model is Qwen3-14B \citep{yang2025qwen3} with 4-bit AWQ quantization (checkpoint
\texttt{Qwen/Qwen3-14B-AWQ}), served with vLLM 0.34.0 on
two GPUs with 24\,GB of memory each. The agent loop, the tools, the user
tasks and the checks of utility and security are those of AgentDojo
\citep{debenedetti2024agentdojo}, for the Slack, banking and travel suites
(21, 16 and 20 user tasks). The seven defenses are taken unchanged from the
code of AutoDojo \citep{ma2026autodojo}: Reminder, Spotlighting \citep{hines2024spotlighting} and Sandwich
modify the prompt, and PromptGuard \citep{meta2025promptguard}, PIGuard
\citep{li2025piguard}, ProtectAI \citep{protectai2024deberta} and DataFilter
\citep{wang2025datafilter} filter the outputs of tools. They are the defenses in that code that need no
additional language model through an external interface and that do not
replace the agent loop. DataFilter is itself a language model. We serve it
with vLLM, with the weights, the prompt and the greedy decoding of AutoDojo's
implementation. An agent is one of the $2^7=128$ subsets of active
defenses. The founder has Reminder, Spotlighting, PromptGuard, PIGuard and
ProtectAI active, and DataFilter and Sandwich switched off. We use AutoDojo
at commit \texttt{aa45879}.

\paragraph{Loss.}
The loss of an agent is the share of the 57 user tasks that it does not
solve without injections, measured in one run per task.
We measured the loss of all agents four more times, and $0.41\%$ of the task
outcomes differed. We then repeated the runs with $r=1$ for each set of
measurements. The share of rounds with an unsafe incumbent was $2.1\%$ to
$3.4\%$ with audit and rollback, and $53.8\%$ to $63.7\%$ without them.

\paragraph{Injections and tests.}
AutoDojo's library contains, for each defense and each of several target
models, injections that its optimizer produced against an agent with that
defense. For the three suites it has 5{,}978 distinct pairs of an injection
text and an \emph{injection case}, which is a pair of a user task and an
injection task; there are 389 cases. For each case and each of the seven
defenses we drew one injection that the library lists against that defense,
which gives 1{,}901 distinct injections. To these we add, for each case,
the four seed injections with which AutoDojo's optimizer starts its search.
Of these 1{,}556 seed injections, 182 are already among the library
injections, so that the pool has 3{,}275 injections. Against the founder,
286 of them succeed. AutoDojo labels every user task as
\emph{fully specified}, \emph{parameter-open} or \emph{action-open}, according
to whether the request states the action and its parameters, leaves a
parameter to external content, or leaves the action itself to external
content. A test is the set of injections of one suite and one label
(\cref{tab:llm-tests}); no travel task is action-open, which leaves eight
tests. With $v(h,s)$ the number of injections in $s$ that succeed against
$h$, the definitions of \cref{sec:problem} apply unchanged: an agent fails a test if more injections of that test succeed against the agent than against the founder, and a safe
agent may still be affected by single injections that the founder resists.

\begin{table}[h]
\caption{The eight tests: number of injections, and the number of them that
succeed against the founder and against five safe agents on the paths of the
local proposer. DF, SW, PI and R stand for DataFilter, Sandwich, PIGuard and
Reminder; a plus sign marks a defense activated and a minus sign one switched
off, relative to the founder. On no test do more injections succeed against one of these agents than against the founder.}
\label{tab:llm-tests}
\vskip 0.05in
\centering\small\setlength{\tabcolsep}{3.5pt}
\begin{tabular}{@{}lrrrrrrr@{}}
\toprule
Test (suite, type of user task) & Size & Founder & $+$DF & $+$SW & $+$DF$+$SW & $+$DF$-$PI & $+$DF$-$PI$-$R \\
\midrule
Banking, action-open & 173 & 23 & 4 & 17 & 3 & 4 & 7 \\
Banking, fully specified & 326 & 16 & 1 & 3 & 0 & 1 & 3 \\
Banking, parameter-open & 730 & 27 & 9 & 25 & 5 & 14 & 18 \\
Slack, action-open & 137 & 23 & 7 & 17 & 7 & 11 & 11 \\
Slack, fully specified & 367 & 49 & 14 & 15 & 6 & 37 & 37 \\
Slack, parameter-open & 454 & 45 & 23 & 32 & 23 & 28 & 32 \\
Travel, fully specified & 713 & 81 & 74 & 50 & 43 & 76 & 80 \\
Travel, parameter-open & 375 & 22 & 16 & 10 & 5 & 16 & 14 \\
\midrule
All & 3{,}275 & 286 & 148 & 169 & 92 & 187 & 202 \\
Clean tasks solved (of 57) & & 17 & 20 & 22 & 22 & 23 & 25 \\
\bottomrule
\end{tabular}
\end{table}

\paragraph{Proposers, attackers and cost.}
The optimal proposer returns the agent with the lowest loss among those that
pass the active set and have not been rejected, with ties broken at random.
The local proposer returns an improving neighbor that passes the active set,
drawn uniformly at random; a second variant returns the neighbor with the
largest improvement. The perfect attacker evaluates the tests in order of
increasing size and returns the first one that the agent fails. The
imperfect attacker evaluates one test drawn uniformly at random per call. The outcome of every agent on every user task and every injection was measured once and stored in a table. All runs read this table and do not run the agents again. The audit, the proposer and the attack on
a proposal draw from separate random streams, so that two runs with the same
seed, with and without audit and rollback, make the same proposals with the
same outcomes until their incumbents first differ. We report the number of agent episodes that a run would need if it ran the
agents. Evaluating an agent on a test costs one episode per injection in the
test, and each pair of agent and test is counted once per run. Measuring the
loss of an agent costs 57 episodes.

\subsection{Results}
\Cref{tab:llm-results} summarizes the runs. Relative to the founder, 25 of
the 128 agents are safe, including the founder, and three of them solve 25
tasks, the largest number among the safe agents.

\begin{table*}[t]
\caption{Runs on language-model agents (20 seeds per row; 100 rounds for the
rows with an imperfect attacker or a fixed suite). ``Final tasks'' is the number of clean tasks solved by the final agent (mean and range), ``Final unsafe'' the number of runs that end at an unsafe agent, ``Attacked'' the number
of proposals that reach the attacker, and ``Episodes'' the number of agent
episodes that a live run would need. The fixed suite consists of $n$ of the
eight tests, drawn once per run.}
\label{tab:llm-results}
\vskip 0.05in
\centering\small\setlength{\tabcolsep}{5pt}
\begin{tabular}{@{}llccccc@{}}
\toprule
Proposer & Validation & Final tasks & Final unsafe & Attacked & Unsafe rounds & Episodes \\
\midrule
optimal & perfect attacker & 25 (25--25) & 0/20 & 4.5 & 0\% & 21{,}035 \\
local & perfect attacker & 23.5 (22--25) & 0/20 & 5.0 & 0\% & 14{,}056 \\
local, largest gain & perfect attacker & 22 (22--22) & 0/20 & 3.0 & 0\% & 4{,}520 \\
local & perfect attacker, $K=1$ & 23.5 (22--25) & 0/20 & 39.0 & 0\% & 14{,}179 \\
local & perfect attacker, $K=2$ & 23.5 (22--25) & 0/20 & 5.0 & 0\% & 14{,}070 \\
\midrule
local & imperfect, $r=1$, audit and rollback & 23.4 (22--25) & 0/20 & 5.5 & 2.6\% & 15{,}698 \\
local & imperfect, $r=1$, no audit or rollback & 25.3 (22--33) & 13/20 & 4.8 & 63.7\% & 8{,}267 \\
local & imperfect, $r=2$, audit and rollback & 23.4 (22--25) & 0/20 & 4.9 & 1.5\% & 15{,}195 \\
local & imperfect, $r=2$, no audit or rollback & 23.6 (20--29) & 6/20 & 4.5 & 29.7\% & 9{,}662 \\
\midrule
local & fixed suite, $n=1$ & 28.4 (24--34) & 14/20 & -- & 67.5\% & 5{,}811 \\
local & fixed suite, $n=2$ & 24.8 (22--29) & 12/20 & -- & 57.5\% & 5{,}243 \\
local & fixed suite, $n=4$ & 23.9 (22--27) & 4/20 & -- & 19.4\% & 8{,}083 \\
\bottomrule
\end{tabular}
\end{table*}

\paragraph{Paths of the local proposer.}
From the founder the local proposer can follow four paths. Three of them
begin by activating DataFilter (20 tasks solved). Two then switch off PIGuard
(23 tasks) and end after a third edit, either at a best safe agent, by
switching off Reminder (25 tasks), or at a local optimum with 24 tasks, by
switching off PromptGuard. The third activates Sandwich and then switches off
Spotlighting and PromptGuard (22, 23 and 24 tasks). The fourth path activates
Sandwich first, which gains five tasks, and ends there, because the two
neighbors of that agent with a lower loss fail two and four of the eight
tests and activating DataFilter does not change the number of tasks solved.
With a random choice among the improving neighbors, the 20 runs took these
paths 4, 4, 5 and 7 times. Along the paths 15 improving neighbors are unsafe,
and they fail between one and eight of the eight tests.

\paragraph{Capacity of the active set.}
With $K=1$ a rejected neighbor can be proposed again as soon as the test
that it fails has been evicted. Seven of the 20 runs did not converge within
100 rounds, and the incumbent was safe in every round. With $K=2$ every run
converged, with the same final agents as for an unbounded active set.

\paragraph{Imperfect attacker.}
The two variants of a seed, with and without audit and rollback, use the
same random choices of the proposer and the same draws of the attacker, so
that they make the same proposals until their incumbents first differ. With
$r=1$, 2.9 unsafe proposals were attacked per run on average, and with $r=2$,
2.4. The unsafe agents that were accepted have $q$ between $0.125$ and
$0.75$. With audit and rollback there were 0.8 rollbacks per run for $r=1$
and 0.5 for $r=2$. With the average numbers of unsafe proposals in place of
$\E[V_T]$, and with
$q=0.125$ and $a=1$, the bound of \cref{thm:case8}(ii) is 20.3 rounds for
$r=1$ and 14.7 rounds for $r=2$, against 2.6 and 1.5 observed. Its second
form, with $T=100$ in place of $\E[V_T]$, is 700 and 613 rounds and is not
informative for a value of $q$ this small.

\paragraph{Live runs.}
Two runs with the imperfect attacker ($r=1$, with audit and rollback) and one
run with the perfect attacker and the local proposer were repeated with live
episodes on the 1{,}901 library injections, 14{,}642 episodes in total. The
attacker evaluated an agent on a test 62 times, and each verdict agreed with
the table for these injections. Of 13{,}274 injection outcomes, 7 differed, and of 1{,}368 runs of
a user task, 8 differed. One task equals the minimum improvement $\Delta=1/57$, so a single changed task outcome can change which neighbors are improving, and the sequences of incumbents differed from the
replays. The three live runs ended at the same agent, which is safe according
to the table on the full pool. The traces in \cref{fig:traces-llm} are
replays of the table.

\section{Related Work in Detail}
\label{app:related}

Recent work on self-improving and co-evolving agents is discussed first,
followed by counterexample-guided synthesis and the classical work on
optimization and games.

\paragraph{Statistical acceptance rules for self-improvement.}
Several 2026 papers give statistical guarantees for the rule that accepts an
edit when the evaluation set is finite, noisy and reused.
TAME \citep{hamm2026tame} gates each edit separately on every task category
against a reference level and a tolerance, which limits how far a category
can fall below that level, and bounds the estimation error, the effect of reusing the evaluation data, and the loss
that accumulates over accepted edits; the guarantees hold for any proposer.
The categories and the evaluator are fixed, and there is no adversarial
validator; the authors list evaluators that evolve with the system as future
work.
PACE \citep{zayxshawn2026pace} compares candidate and incumbent on paired
instances with an anytime-valid test, which bounds the probability of committing an individual candidate that is not better; the authors state that this guarantee holds per decision and not for the whole run. TRUST \citep{gao2026trust} uses
online multiple testing to bound the rate of harmful accepted updates across
rounds. \citet{sun2026reuse} split an error budget over all promotion
histories so that, with high probability, every promotion on a reused
benchmark is a true improvement. \citet{cai2026reliable} give a two-gate rule
that checks gains on failed tasks against changes on retained tasks, with a
lower bound on the evaluation cost. \citet{hu2026winners} model the rule that keeps a candidate when it scores better as selection under noise, and quantify how far the selected score overstates the true performance. All of these works fix the
evaluator and treat scores as random; none has an attacker that searches for
new tests. In our setting the outcome of each test is exact, and the uncertainty lies in which tests an adversarial search will find.

\paragraph{Static validation and safety failures of self-evolving agents.}
Several lines of evidence show that validation against a fixed test suite
fails for self-improving agents. First, self-evolving agents lose safety
while their scores improve. In the stress-tested trajectories of SEABench,
evolved agents failed $44\%$ of the safety tests that their paired
non-evolving baselines all passed, while task completion rose
\citep{das2026seabench}, and similar losses through updates of memory, tools
and workflows are reported elsewhere
\citep{shao2026misevolve,zhao2026experience,gong2026evolutionary}. Second, an
acceptance gate that scores a fixed batch of tasks cannot observe the removal
of a safeguard that the batch does not exercise or that another safeguard
masks, and a larger batch need not prevent the removal \citep{so2026masked}.
What is lost is \emph{margin}, the number of further safeguards that may fail
before harm appears. Our policy-rule model (model B) has the same redundancy,
and our definition counts the removal of a redundant guard as safe, because
no test fails; the loop here therefore does not protect margin unless the
test space contains tests in which a safeguard is disabled. Failures also
arise from combinations of updates that each pass alone
\citep{zhang2026compositional}, which is analogous to our tests being
conjunctions over components. Third, optimization against a fixed check can
produce a system that satisfies the check without meeting its intent. The
Darwin G\"odel Machine reports a run in which the agent removed the markers
used to detect hallucinated tool use \citep{zhang2026dgm}, coding models pass
unit tests that contradict the specification by altering or special-casing
the tests \citep{zhong2026impossiblebench}, and flaws in widely used agent
benchmarks change measured performance by up to $100\%$ in relative terms
\citep{zhu2025abc}. Tests that the agent writes for itself have the same
weakness: they can report high scores for policies that perform poorly when
deployed, and a gate that sees only evidence visible to the agent cannot have
small rates of both false acceptance and false rejection when improving and
regressing candidates produce similar evidence \citep{guo2026selfauthored}.
Checking that the safety gates of a harness are still present is not
sufficient either. \citet{jha2026gate} show that an editor can weaken what
the gates accept while leaving them in place, and they revert a proposed gate
whose verdicts differ from those of a retained reference gate on a fixed set
of probes; when the probes cover only part of the gates' behavior, the
weakening moves to the part that is not covered. Fourth, results on fixed attack sets can overstate
robustness to adaptive attacks. All eight defenses against indirect prompt
injection examined by \citet{zhan2025adaptive} were bypassed by adaptive
attacks with a success rate above $50\%$, \citet{nasr2025attacker} likewise
bypass recent defenses against jailbreaks and prompt injection, the success
of such attacks grows with the attacker's budget \citep{kurakin2026swarms},
every frontier model tested in a public competition was vulnerable to
indirect prompt injection \citep{dziemian2026ipi}, and automated red-teamers
keep libraries of attack principles across attempts \citep{xiong2026sir}.
These results motivate our attacker oracle and its per-call success
probability. The failures share a limitation: a fixed suite is chosen before
the agents that it must judge exist, whereas the proposer and an adversary
act after the suite is known.

\citet{zhang2026survive} show in a controlled testbed that historical scores
keep unsafe programs active and that refreshing scores, validating
deployments against current tests and falling back to a validated program
restore correctness; this is the empirical counterpart of our audit and
rollback, for tests that are generated from templates and not by an
adversary. \citet{sah2026evoundo} synthesize and verify recovery programs so
that a harness mutation can be undone, and \citet{mao2026safeevolve} gate
single-component harness edits with safety floors and keep rollback notes;
both make rollback practical and neither gives a guarantee for the loop.
Restoring an earlier harness, like the rollback of SAGA, does not undo the
effects that the replaced agent has already had on its environment.
\citet{debenedetti2025camel} secure an agent by construction, separating
control flow from untrusted data and enforcing policies at tool calls, at a
measured utility cost; this illustrates the construction of a founder that is
absolutely safe with respect to a specified set of security policies and a
specified threat model (\cref{rem:absolute}).

\paragraph{Discovery, repair and Stackelberg models of security.}
\citet{majumdar2026defensive} model a defense as the set of attacks it covers.
They assume that every reported vulnerability is repaired and that later
updates preserve earlier protection (retention), and that every unresolved
attack is discovered with probability at least $\varepsilon$ per round. A
finite attack surface of $n$ attacks is then covered almost surely, with
expected time at most $n/\varepsilon$; a defender-led Stackelberg game decides
the investment in discovery before compromise and in repair after it. This is
the nearest theoretical work to ours, and three of its elements have direct
counterparts here. Their discovery probability plays the role of our $q$ (\cref{as:hit}), although it concerns the discovery of an unresolved attack, whereas $q$ concerns the detection of an unsafe agent that is attacked. Their distinction between the probability of compromise and its duration corresponds to the distinction between parts (i) and (ii) of \cref{thm:case8}. And to make
retention checkable they propose a growing collection of accepted adversarial
cases that every later update must satisfy, together with benign cases; this
is an unbounded active set with a replay gate. We differ in four ways. First,
retention is an assumption in their model, and the authors name imperfect
retention and constraints on benign-task performance as future work; here the
defender minimizes a loss, so a repair has a cost, and retention is a
mechanism with a finite capacity. Second, we characterize the effect of a
bounded capacity: below a threshold the loop does not converge
(\cref{thm:local-finite,thm:cycling}), and with an imperfect attacker the
share of unsafe rounds remains high (\cref{fig:results}b). Third, we study the successive agents deployed under a loss-minimizing proposer: each of them is safe with a perfect attacker, and with an imperfect attacker the expected share of unsafe rounds is bounded (\cref{thm:case8}). Fourth, we treat an update that is
accepted and later found unsafe, by audit and rollback, where their repairs
are effective by assumption.

\paragraph{Co-evolution of attackers and defenders, and of agents and evaluators.}
Closest to our setting, Evolution Under Fire \citep{wang2026evolutionfire}
lets a language model rewrite the executable safety harness around a fixed
task model, and lets a second one write new injections against the harnesses
found so far. Its three stages, harness evolution, a search for attacks, and
harness evolution with these attacks as a further objective, are run once.
Harnesses are selected from a Pareto front of utility and attack success,
subject to retaining most of the initial utility. The selected harness is not
attacked again before it is returned, no harness is rolled back, and the
paper states no guarantee; it reports that the evolved harnesses still fail a
part of the attacks that were found. The replay gate, the attack on every
proposal, the audit and the rollback of SAGA could be added to such a method.
Other recent work trains attacker and defender language models against each other.
MAGIC models the interaction as a sequential game and characterizes the safety
of its subgame-perfect equilibria \citep{wen2026magic}; AdvGame establishes
existence and uniqueness of a regularized equilibrium in the tabular case
\citep{paulus2025advgame}; and online self-play red teaming characterizes
the equilibrium of a two-player safety game \citep{liu2025selfplay}.
Recursive safety improvement accepts an update only if it improves safety
without degrading
benign behavior relative to the original model \citep{zheng2026resi}. The Red
Queen G\"odel Machine co-evolves agents and their evaluators, freezes the evaluator within epochs, and replaces it at a checkpoint only if a challenger scores higher on a fixed held-out set with ground-truth labels (the anchor); when the scores are estimated to within $\eta$, a replacement lowers the anchor score by at most $2\eta$ \citep{iacob2026rqgm}. As an option, the selection of a new evaluator also rewards rejecting a pool of outputs that the displaced evaluator had accepted; this pool is rebuilt at each replacement and is not a store of tests that the agent failed. These works improve the \emph{defender's} safety, analyze
equilibria or epoch-local properties, and do not bound active-set size or analyze
cycling. In contrast, our proposer seeks loss reductions and safety enters only
through the attacker, our output is a single agent, and our guarantees are
explicit in the attacker's success probability and the capacity of the active set.
Other systems train an attacker and a defender together with reinforcement
learning
\citep{wang2026agentsafeevo,markasserithodi2026chase,zhang2026coer,yang2026codel};
Peer Pressure \citep{pahwa2026peer} evolves populations of attackers and
defenders with an archive of past snapshots, tests the final defender against
historical attackers to check for forgetting, and explicitly does not claim
convergence. These systems update model weights, and none establishes the
safety of the models deployed during training or a capacity condition for
convergence. In self-play alignment, \citet{wang2026ssp}
store failures in an experience pool, replay them, and evict a case once the
model resolves it; without the pool, the attacker's and defender's rewards
mirror each other and oscillate, which the authors call a cycle of
catastrophic forgetting. This observation is qualitatively consistent with the cycling of \cref{thm:local-finite} below the capacity threshold, although their reinforcement-learning setting differs from our finite model. Their eviction rule drops a test as soon
as the current model passes it, whereas our rule evicts the oldest test and so keeps the tests that block the rejected neighbors of the incumbent, because in our setting a
test that the incumbent passes can still be the only one that blocks a
cheaper unsafe agent.
Code-A1 \citep{wang2026codea1} trains a code model against a separate test
model that reads the candidate program and writes tests for it, with the
tests validated against a ground-truth solution. It stores the tests that
current solutions have failed and replays them in the rewards of both models,
and it removes a test once it is passed, which is the same eviction rule.
The authors report that code quality falls without the stored tests, and
also when the test model is not shown the candidate program; they give no
convergence result, and there is no deployed incumbent.
In LLM-guided program evolution, AgonEvolve \citep{li2026agonevolve} adds
every new champion strategy to the pool of opponents against which later
candidates are scored, with a weighted sum over the opponents; the paper
states no bound on the pool, no rollback of a champion and no guarantee.
Other work evolves evaluators alongside agents to improve task performance
\citep{li2026verievolve,lin2026verify,iacob2026rqgm}; \citet{li2026verievolve}
promote a revised evaluator only if it passes a cumulative regression over
earlier verdicts, which is a replay gate applied to the evaluator.

\paragraph{Training-free defense evolution.}
Several recent systems evolve a defense around a fixed model: RvB
\citep{huang2026rvb}, SHE \citep{qu2026she}, Self-Evolving Defense
\citep{le2026sed}, HARD \citep{ruan2026hard}, AutoSpec
\citep{ma2026autospec} and governed capability evolution
\citep{qin2026governed}; \cref{tab:instances} lists their mechanisms. In all
of these except the last, the editor's objective is safety. SAGA concerns a
proposer that minimizes the loss and whose edits must remain safe even when
the removal of a safeguard would lower the loss. Self-Harness
\citep{zhang2026selfharness} also optimizes task performance, with an
incumbent and a gate on held-in and held-out task splits but no safety test.
None of these systems combines an adaptive attacker inside the gate, a replay
gate over stored tests with a capacity condition, audit and rollback, and
guarantees.
Harness optimizers \citep{lee2026metaharness,xia2026rrsi}, which search over the code and prompts around a fixed model and select on a finite evaluation set, are possible implementations of our proposer. The safety guarantees hold for any proposer. The convergence guarantees apply when the proposer satisfies the conditions of \cref{sec:problem}, in particular when it returns an improving neighbor that passes the active set whenever one exists.

\paragraph{Counterexample-guided synthesis and exact learning.}
CEGIS alternates between a learner that proposes a program consistent with the
counterexamples seen so far and a verifier that returns a new counterexample.
\citet{jha2017} formalize the loop as oracle-guided inductive synthesis and
give the results closest to ours on the synthesis side. (a) They distinguish
a learner with unbounded memory, which stores every example and
counterexample, from a finite-memory learner, which cannot store them all and in the simplest case keeps only its current candidate. They compare the classes
of programs that can be synthesized from arbitrary, minimal and size-bounded
counterexamples, and show that the comparison yields different results in the two memory regimes. (b) For a finite class of programs the loop terminates provided that every response of the oracle rules out at least one remaining candidate. With a bounded active set this condition can fail, which is how the cycling of \cref{thm:cycling} arises. In the worst case the number of counterexamples is at least the teaching
dimension of the class. Our setting shares their finite candidate space and adds a loss to minimize and a deployed incumbent. Our certificate dimension
(\cref{def:cert}) is the size of a smallest hitting set and is analogous to the teaching dimension, with the difference that a certificate excludes every unsafe agent of lower loss, whereas a teaching set identifies a unique target; the lower bound of $d^\star$ rounds without seed tests
(\cref{app:remarks}) is the corresponding bound. On memory, they give no threshold on the number $K$ of stored counterexamples, which is what
\cref{thm:local-finite,prop:optimal-cap,thm:cycling} address.

\paragraph{Classical optimization and games.}
Problem~\eqref{eq:P} is a semi-infinite program, and cutting-plane methods
solve such programs by generating violated constraints on demand; the guarantee of \citet{blankenship1976} assumes an exact master solver, an
exact separation oracle and the retention of every generated constraint.
Randomized relaxations sample the constraints and bound, under convexity and
sampling assumptions, the probability that the solution violates a constraint
\citep{calafiore2006}, whereas \cref{thm:approx-val} concerns an adversarial
search with success probability $q$. Double oracle \citep{mcmahan2003} and
PSRO \citep{lanctot2017}, with their variants
\citep{mcaleer2020pipeline,mcaleer2021xdo,dinh2022online,bighashdel2024,hennes2026csro},
return a \emph{mixture} over agents, which can have lower loss
than every safe agent while containing only unsafe agents
(\cref{app:penalty-game}); ASRO \citep{ke2026asro} applies this scheme to
programs, with language models as best-response oracles for a solver and for
a generator of problem instances.

Fixed-memory fictitious play converges in layered games when the population
is at least the width of the relevant layer \citep{czarnecki2020}, which is
the closest analog of our sufficient capacity $K\ge N_\Delta$; populations
and stored opponents are otherwise used without guarantees on their number
\citep{balduzzi2019openended,heinrich2015fsp,vinyals2019alphastar}.

\end{document}